\documentclass[letterpaper]{article} 
\usepackage{aaai2027}
\usepackage[hyphens]{url} 
\usepackage{graphicx} 
\usepackage{natbib} 
\usepackage{caption} 
\usepackage{amsmath}
\usepackage{amssymb}
\usepackage{booktabs}
\usepackage{multirow}

\graphicspath{{figures/}}

\title{Controlled Attribution for Selective Visual Reinspection in Multimodal LLMs}
\author{Chenghao Yue\textsuperscript{1}, Yu Luo\textsuperscript{2}, Yuanlong Zhang\textsuperscript{1}\corresponding}
\affiliations{\textsuperscript{1}School of Life Sciences, Tsinghua University\\
\textsuperscript{2}SEEN-E Robotics\\
yuech26@mails.tsinghua.edu.cn, roythu95@gmail.com, yuanlongzhang@mail.tsinghua.edu.cn}

\newenvironment{evidencetable}
  {\begin{table}[!ht]\centering}
  {\end{table}}
\newenvironment{evidencetop}
  {\begin{table}[!t]\centering}
  {\end{table}}

\begin{document}
\maketitle
\begin{abstract}
Multimodal large language models typically apply one visual processing path to questions with sharply different evidence requirements. A localized second view can reveal small objects or text, but it can also add cost, remove global context, or induce a generic second-pass effect. Accuracy gains alone therefore leave the source of improvement ambiguous. We present a controlled study of selective visual reinspection for frozen multimodal models. Active utility records repairs of incorrect direct answers and harms to correct ones, while matched controls replace the question-conditioned crop with a repeated original image, center crop, or random crop. On the pooled detail-centric family, localized reinspection outperforms all three controls under cluster-aware tests, while confidence routing concentrates positive utility on selected examples. A fixed-answerer intervention raises InternVL3 accuracy when its self-predicted crop is replaced by a Qwen-predicted crop, indicating that localization quality is a major bottleneck on V$^{\!*}$. MMVP and Diagram+Table reveal generic reconsideration and lost-context failure modes. Reinspection helps when the acquired view supplies relevant evidence without removing necessary context.
\end{abstract}

\begin{links}
\link{Code}{https://github.com/detimage123/SVR}
\end{links}
\section{Introduction}

Multimodal large language models have achieved strong performance in visual question answering, document understanding, grounding, and multimodal reasoning \citep{flamingo2022,blip22023,llava2023,gpt4v2023,qwen25vl,internvl3}. Under a standard inference configuration, however, the same visual processing strategy is generally applied to every question despite substantial variation in the evidence required for answering. A global scene question may be resolved from the initial representation, whereas recognizing a distant object, a small logo, or a compact text field may require a finer view. Detail centric benchmarks such as V$^{\!*}$ \citep{vstar2024} and HR-Bench \citep{hrbench2024} make this mismatch particularly visible.

\begin{figure}[t]
\centering
\includegraphics[width=\linewidth]{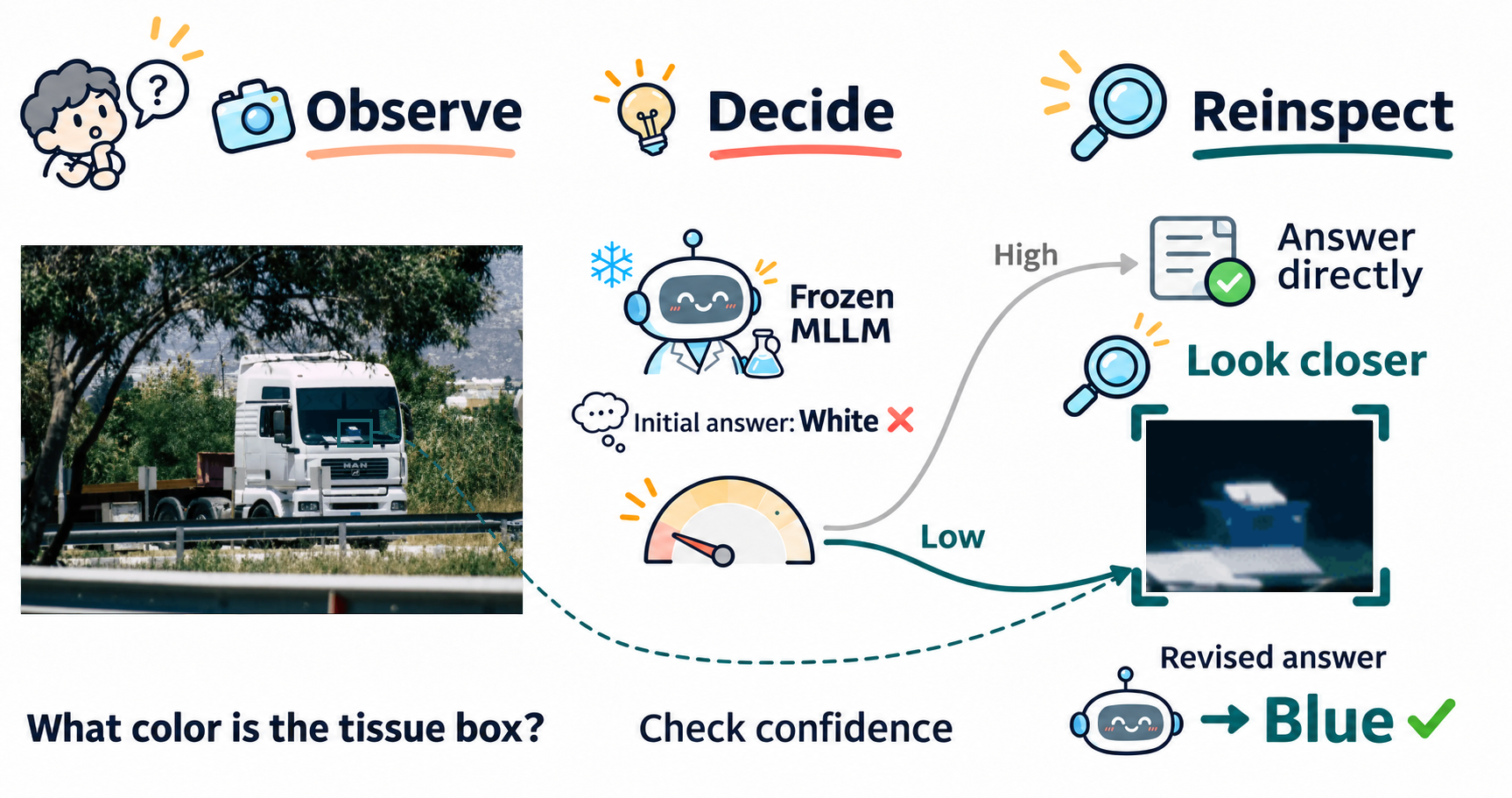}
\caption{Selective visual reinspection. The low-confidence direct pass selects ``White'' incorrectly, and a question-conditioned crop exposes the blue tissue box and recovers the correct answer. The later matched-control analysis tests whether this repair is localization-specific or a generic second-pass effect.}
\label{fig:teaser}
\end{figure}

Prior work enables MLLMs to revisit visual evidence at inference time \citep{vstar2024,zoomeye2025,zoomrefine2025,refocus2025,vtoolr12026}. Their gains may come from question-conditioned evidence, any second image, or another decoding opportunity. ActiView evaluates active perception \citep{actiview2025}.

This distinction matters as visual computation becomes adaptive. Existing work routes capacity across experts or reduces visual-token cost \citep{r2t22025,bengio2015,switch2021,fastvlm2025,visionzip2025}. Visual reasoning systems also extend inference through long-chain reasoning \citep{visualcot2024,insightv2025,thinkmorph2026}. Confidence-gated cropping alone leaves the attribution question unresolved. A useful second view should have \emph{positive relative utility}. It should repair errors more often than it harms correct answers, and its gain should survive controls that remove question-conditioned localization.

A direct-versus-active comparison leaves that question open. Localized reinspection simultaneously changes image content, visual-token allocation, multimodal context, and the number of decoding opportunities. Its apparent benefit may therefore be reproduced by repeating the original image or by using a question-independent crop. An uncertain direct answer also has several possible outcomes. Reinspection can correct it, leave it wrong, or overturn a correct prediction. The relevant routing target is the utility of the active prediction relative to the already available direct prediction.

Reinspection helps only when the direct error is repairable, the crop captures the missing evidence, and the answerer can use it without losing necessary context. This decomposition links selective routing to controlled attribution and separates failures that end-to-end accuracy conflates.

We study selective visual reinspection as a controlled test-time resource for frozen MLLMs. A frozen Qwen2.5-VL model answers directly and exposes option confidence. Selected examples use a fixed one-step find-then-zoom procedure and answer from the original image and crop. Our evaluation combines matched two-view controls, a predefined detail-centric family with cluster-aware inference, boundary regimes with limited crop utility, and a localization-source intervention that separates acquiring evidence from using it.

Localized reinspection outperforms all matched controls in the predefined pooled detail-centric family. MMVP instead reveals a generic second-pass effect, while Diagram+Table shows failures caused by lost global context. Selective routing retains much of the available gain while avoiding many second views. The fixed-answerer intervention indicates that localization quality is a major bottleneck on V$^{\!*}$.

Our contributions are threefold.
\begin{itemize}
\item We formulate selective visual reinspection through relative active utility, separating repair opportunities from direct-answer difficulty while accounting for harm.
\item We develop matched two-view controls and cluster-aware family-level tests that isolate the contribution of question-conditioned localization from generic second-pass and magnification effects.
\item We characterize when reinspection helps and where it fails through routing, robustness, boundary-regime, and fixed-answerer localization-source analyses.
\end{itemize}

\section{Related Work}

\paragraph{Visual search and active looking.} V$^{\!*}$ and ZoomEye search high-resolution images for task-relevant evidence, while Zoom-Refine predicts a relevant box and revises an initial answer from the resulting crop \citep{vstar2024,zoomeye2025,zoomrefine2025}. ActiView evaluates active perception, while ReFocus and VTool-R1 integrate image operations into longer reasoning \citep{actiview2025,refocus2025,vtoolr12026}. We hold a one-step backend fixed and test whether the selected region, rather than a generic second view, explains the gain.

\paragraph{Adaptive visual computation.} Conditional computation selects whether to invoke additional capacity \citep{bengio2015,switch2021}, and R2-T2 reroutes multimodal mixture-of-experts inference \citep{r2t22025}. AdaptVision learns coarse-to-fine visual acquisition, while LazyMCoT uses first-token statistics to route uncertain examples before collaborative grounding \citep{adaptvision2026,lazymcot2026}. Our RouterV2 experiment uses LazyMCoT's released router with our backend; we study utility and attribution rather than propose a router.

\paragraph{Multimodal test-time reasoning.} Visual CoT incorporates local visual evidence, Insight-V separates reasoning from summarization, and ThinkMorph interleaves text and images \citep{visualcot2024,insightv2025,thinkmorph2026}. We provide an attribution protocol for a single additional view before scaling the visual reasoning loop. Repeat-original, center-crop, and random-crop controls separate question-conditioned localization from generic second-pass and magnification effects. Treating the second image as an experimental variable reveals which evidence transformation changes the answer.

\section{Method}\label{sec:method}

\subsection{Problem Setup and Direct Pass}

Let $I_i$ be an image, $x_i$ a multiple-choice question with option set $\mathcal{Y}_i$, and $y_i$ the correct option. A frozen base MLLM produces a direct prediction $\hat y_i^d$. Let $z_{i,k}$ be the first-answer-position logit for option $k$. We normalize only over valid option tokens,
\begin{equation}
p_i(k)=\frac{\exp z_{i,k}}{\sum_{k'\in\mathcal{Y}_i}\exp z_{i,k'}},\qquad p_i^*=\max_{k\in\mathcal{Y}_i}p_i(k).
\label{eq:confidence}
\end{equation}
The prompt constrains the response to an option label, and $d_i=\mathbb{1}[\hat y_i^d=y_i]$ denotes direct correctness. This yields a single-pass confidence score; we also evaluate option entropy and the top-one-to-top-two margin.

The direct pass serves two purposes. It supplies an answer that can be returned immediately, and it exposes a low-cost signal for deciding whether another visual view is worth acquiring. This differs from systems that choose a processing route before seeing any answer. The active path must improve an already available prediction.

\begin{figure*}[t]
\centering
\includegraphics[width=0.98\textwidth]{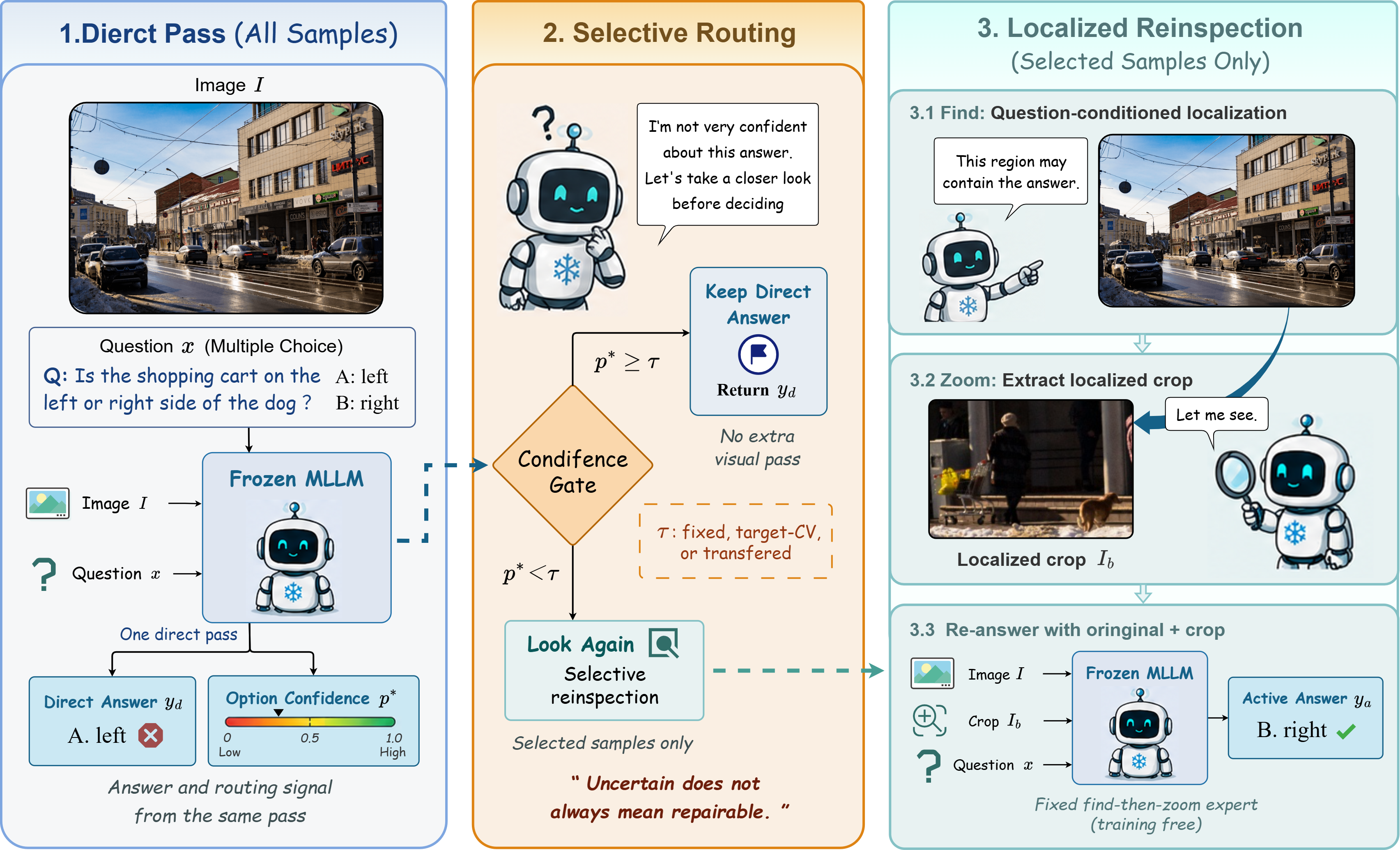}
\caption{Deployed reinspection pipeline. A frozen MLLM returns a direct answer and confidence signal, and low-confidence examples trigger a fixed question-conditioned find-then-zoom pass that reanswers from the original image and crop. Matched controls and repair--harm evaluation are defined separately and are used only for analysis.}
\label{fig:method}
\end{figure*}

\subsection{Localized Reinspection and Active Utility}

For selected examples, a fixed find-then-zoom procedure predicts a question-conditioned bounding box $b_i$. The corresponding crop $I_i^{b}$ is extracted once, and the same frozen MLLM reanswers from $(I_i,I_i^{b},x_i)$ to obtain $\hat y_i^a$. A single reinspection step supports controlled attribution without recursive search or model training.

Let $a_i=\mathbb{1}[\hat y_i^a=y_i]$. A repair and a harm are
\begin{equation}
r_i=(1-d_i)a_i,\qquad h_i=d_i(1-a_i).
\label{eq:repair-harm}
\end{equation}
The per sample active utility is $u_i=a_i-d_i=r_i-h_i$, and the aggregate net uplift is $N^{-1}\sum_i u_i$. This decomposition distinguishes three questions that are often merged. Direct uncertainty measures whether the original answer may be wrong. Repairability measures whether the active path can correct it. Net utility additionally penalizes cases in which reinspection overrides a correct answer. The estimand is paired and relative to the direct prediction on each example. A dataset can contain many uncertain or incorrect direct answers while offering little active utility if the second view cannot repair them. Conversely, a small routed subset can carry substantial utility when repair is concentrated. This paired formulation prevents direct error rate from being interpreted as the expected benefit of reinspection. It also distinguishes datasets with repairable failures from those in which reinspection redistributes errors. Consequently, aggregate uplift and the locations of repair and harm across confidence levels are both needed to determine whether selective allocation is worthwhile.

\subsection{Matched Two View Controls}

Localized reinspection adds a second image, another visual encoding, a modified multimodal prompt, and a second answer opportunity. We therefore construct three controls that retain the answer stage while removing question-conditioned localization.

The \emph{repeat-original} control supplies $(I_i,I_i)$ to test whether another view or decoding opportunity is sufficient. The \emph{center-crop} control uses a deterministic central crop to test question-independent magnification, while the \emph{random-crop} control follows the localized crop-size distribution. We evaluate four random seeds on each detail-centric benchmark. A localized crop should outperform repeat-original when selected content matters, center crop when the target is off center, and random crop across realizations when question conditioning reliably finds useful evidence.

\subsection{Localization Source Intervention}

End-to-end active accuracy conflates evidence acquisition with evidence use. We fix InternVL3-8B as the final answerer and replace only its self-predicted box with a saved Qwen2.5-VL box. Questions, prompts, decoding, benchmark examples, and the answer model remain unchanged; Qwen provides only box coordinates, not answer text, option scores, or other language output.

We also construct center and deterministic random controls that preserve the transferred boxes' width, height, and aspect-ratio distribution while changing location. These geometry-matched controls hold crop scale fixed and test whether location-specific content accounts for the gain. The intervention therefore separates a localization bottleneck from an evidence-utilization bottleneck without changing the final answerer.

\subsection{Selective Routing and Cost}

A threshold router returns the direct answer when $p_i^*\geq\tau$ and the active answer otherwise,
\begin{equation}
\hat y_i^\tau=\begin{cases}\hat y_i^d,&p_i^*\geq\tau,\\\hat y_i^a,&p_i^*<\tau.\end{cases}
\label{eq:routing}
\end{equation}
Let $s_i^\tau=\mathbb{1}[p_i^*<\tau]$ and $\rho_\tau=N^{-1}\sum_i s_i^\tau$. The routed gain is
\begin{equation}
\Delta_\tau=\frac{1}{N}\sum_i s_i^\tau(a_i-d_i),
\label{eq:routed-gain}
\end{equation}
which makes explicit that routing quality depends on selected relative utility, not simply on the selected direct-error rate.

We use five-fold target cross-validation for the main routed operating point. Thresholds are selected on four folds to maximize accuracy, with lower visual cost as the tie-breaker, and evaluated on the held-out fold. Because this setting uses target labels, it characterizes an attainable calibrated operating point rather than a label-free deployment protocol. Fixed thresholds, cross-benchmark transfer, and an empirical harm-constrained variant provide complementary stress tests.

Direct inference has normalized visual encode cost 1. Each routed example that supplies a second view adds one visual encode, so the reported proxy is $C_\tau=1+\rho_\tau\bar c_\tau$, where $\bar c_\tau$ accounts for valid crop production. We additionally perform processor-based visual-token accounting and a limited wall-clock audit. The proxy measures visual encoding allocation, while the audit provides a limited systems view.

\subsection{Statistical Protocol}

Direct, active, routed, and control methods answer the same examples, so we use paired McNemar tests and paired bootstrap confidence intervals. We organize benchmark-level active utility, alternative gate signals, matched controls, and threshold transfer into four multiple-testing families and apply Holm correction within each family. The InternVL3 intervention separately corrects its four planned comparisons. The primary mechanism and routing analyses pool the predefined detail-centric family. HR-Bench-4K and HR-Bench-8K instances sharing a question identifier are treated as one cluster, and we report cluster-aware sign-flip tests and bootstrap intervals.

Family-level pooling follows the declared evidence regime without counting shared HR-Bench questions independently. Benchmark-level results expose within-family heterogeneity.

\begin{figure}[t]
\centering
\includegraphics[width=\linewidth]{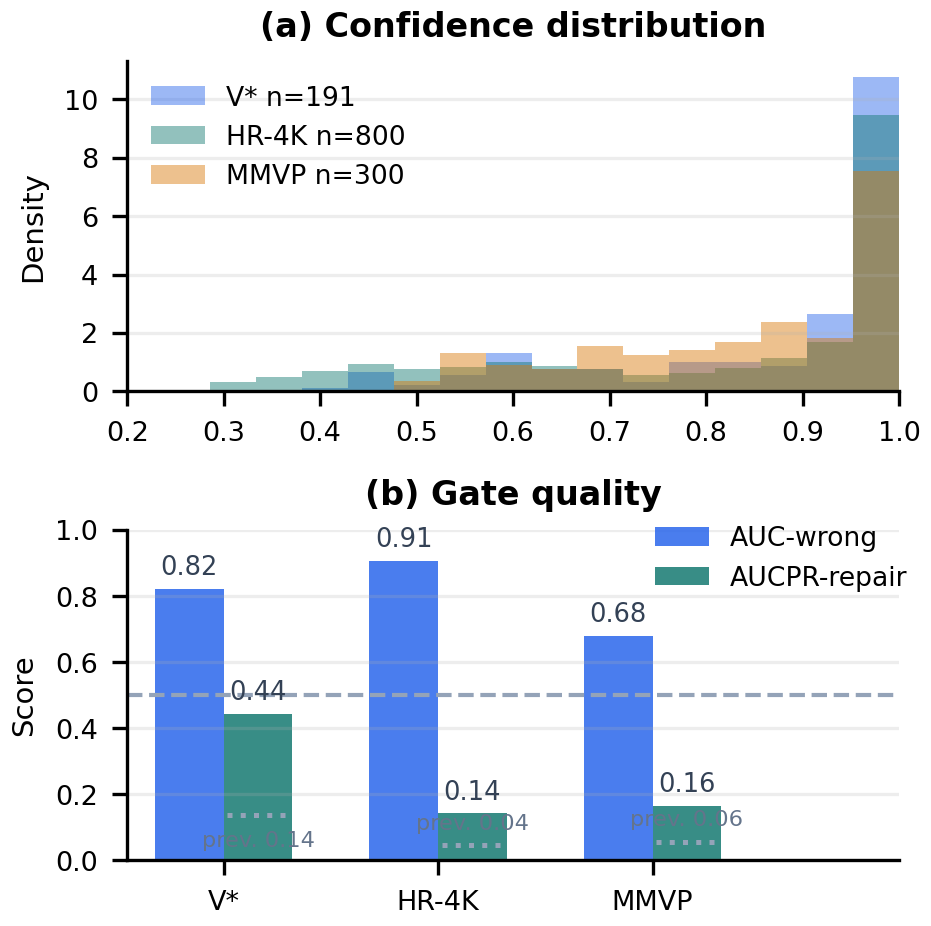}
\caption{Confidence as a routing signal. (a) Direct maximum-option confidence distributions. (b) AUC-wrong measures discrimination of direct errors, whereas AUCPR-repair measures enrichment of repair opportunities; their absolute heights are not directly comparable. The gray dashed line is chance ROC-AUC; green annotations mark repair prevalence, the AUCPR random baseline.}
\label{fig:calibration}
\end{figure}

\section{Experiments}\label{sec:results}

\subsection{Setup}

Qwen2.5-VL-7B-Instruct \citep{qwen25vl} is the primary frozen backbone. The active procedure predicts one box, extracts one crop, and reanswers from the original image and crop using identical answer prompts across active and control conditions. Models run in bfloat16 on A100-40GB GPUs. Invalid boxes fall back to direct inference; control construction is detailed in the supplement.

We evaluate V$^{\!*}$ \citep{vstar2024}, HR-Bench-4K and HR-Bench-8K \citep{hrbench2024}, MMVP \citep{mmvp2024}, and the Diagram+Table and OCR\_CC subsets of MME-RealWorld \citep{mme_realworld2024}. V$^{\!*}$ and HR-Bench form the predefined detail-centric family. The remaining datasets test natural-image, global-structure, and text-reading boundary regimes. Prompts, crop handling, decoding settings, hardware details, seed-level controls, and threshold sweeps are provided with the submission artifacts.

\subsection{Active Utility Across Evidence Regimes}

Table~\ref{tab:utility} decomposes always-active reinspection into repairs and harms. V$^{\!*}$ gains 9.42 points with 13.61 percent repair and 4.19 percent harm. HR-Bench-4K also shows positive net utility with an interval excluding zero. HR-Bench-8K and MMVP are directionally positive, although their intervals include zero. Diagram+Table and aggregate OCR\_CC are treated as boundary regimes.

\begin{table*}[t]
\centering
\begin{minipage}[t]{0.485\textwidth}
\centering
\footnotesize
\setlength{\tabcolsep}{0pt}
\begin{tabular*}{\linewidth}{@{\extracolsep{\fill}}lccccc@{}}
\toprule
Bench ($n$) & Direct & Active & Repair & Harm & Net \\
\midrule
V$^{\!*}$ (191) & 78.53 & 87.96 & 13.61 & 4.19 & $+9.42$ \\
HR-4K (800) & 71.50 & 74.00 & 4.50 & 2.00 & $+2.50$ \\
HR-8K (800) & 68.12 & 68.88 & 5.00 & 4.25 & $+0.75$ \\
MMVP (300) & 72.67 & 75.33 & 5.67 & 3.00 & $+2.67$ \\
Dgm.+Tbl. (5933) & 79.79 & 79.94 & 3.47 & 3.32 & $+0.15$ \\
OCR\_CC (5739) & 88.88 & 89.46 & 2.81 & 2.23 & $+0.58$ \\
\bottomrule
\end{tabular*}
\caption{Always-active localized reinspection. Repair and harm are percentages of all examples, and net is their difference. Confidence intervals and ranking diagnostics are supplementary.}
\label{tab:utility}
\end{minipage}\hfill
\begin{minipage}[t]{0.485\textwidth}
\centering
\footnotesize
\setlength{\tabcolsep}{0pt}
\begin{tabular*}{\linewidth}{@{\extracolsep{\fill}}lcccccc@{}}
\toprule
Bench ($n$) & Direct & Active & Routed & $\Delta$ & Route & Cost \\
\midrule
V$^{\!*}$ (191) & 78.53 & 87.96 & 85.86 & $+7.33$ & 52.36 & 1.50 \\
HR-4K (800) & 71.50 & 74.00 & 73.88 & $+2.38$ & 51.25 & 1.50 \\
HR-8K (800) & 68.12 & 68.88 & 69.00 & $+0.88$ & 23.00 & 1.23 \\
MMVP (300) & 72.67 & 75.33 & 75.00 & $+2.33$ & 33.67 & 1.24 \\
Dgm.+Tbl. (5933) & 79.79 & 79.94 & 80.08 & $+0.29$ & 19.64 & 1.19 \\
OCR\_CC (5739) & 88.88 & 89.46 & 89.48 & $+0.59$ & 24.78 & 1.24 \\
\bottomrule
\end{tabular*}
\caption{Five-fold target-CV routing of the same reinspection path. Active denotes always active. Route is the percentage sent to reinspection, and cost is the normalized visual-encode proxy. Benchmark-level paired tests are supplementary.}
\label{tab:routing-bench}
\end{minipage}
\end{table*}

Low confidence also enriches for repairable examples. Repair AUCPR is 0.443 on V$^{\!*}$ and 0.142 on HR-Bench-4K, compared with prevalences of 0.136 and 0.045. Figure~\ref{fig:calibration} reports direct-error ROC-AUC and repair AUCPR as distinct diagnostics; we do not compare their absolute values. In each case, repair AUCPR is interpreted against its prevalence baseline. Complete intervals, paired tests, and ranking diagnostics are supplementary.

\begin{figure}[t]
\centering
\includegraphics[width=\linewidth]{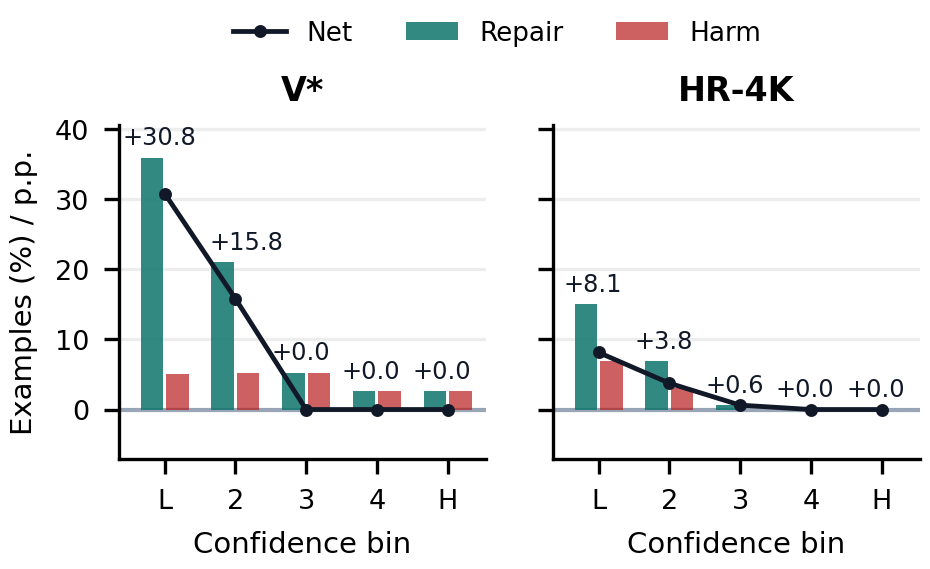}
\caption{Repair, harm, and net utility across benchmark-specific equal-frequency confidence quintiles, ordered from lowest (L) to highest (H). Low-confidence examples concentrate repair opportunities on V$^{\!*}$ and HR-Bench-4K; at high confidence, repair and harm nearly cancel.}
\label{fig:utility-bins}
\end{figure}

Figure~\ref{fig:utility-bins} makes the routing target explicit. The lowest confidence bin yields net gains of 30.77 points on V$^{\!*}$ and 8.12 points on HR-Bench-4K, whereas high confidence bins provide almost no benefit.

\subsection{Can Confidence Allocate Reinspection?}

Table~\ref{tab:routing-bench} reports benchmark-level operating points. Routing retains most always-active gains on V$^{\!*}$ and HR-Bench-4K, with smaller or nondecisive gains elsewhere. On the predefined detail-centric family, it improves accuracy from 70.74 to 72.98 while routing 38.75 percent of examples at normalized cost 1.38. The cluster-aware gain is 2.23 points with $p=0.0010$ and 95\% CI $[0.98,3.57]$; always active reaches 73.20 at cost 1.96.

\begin{figure*}[t]
\centering
\includegraphics[width=0.98\textwidth]{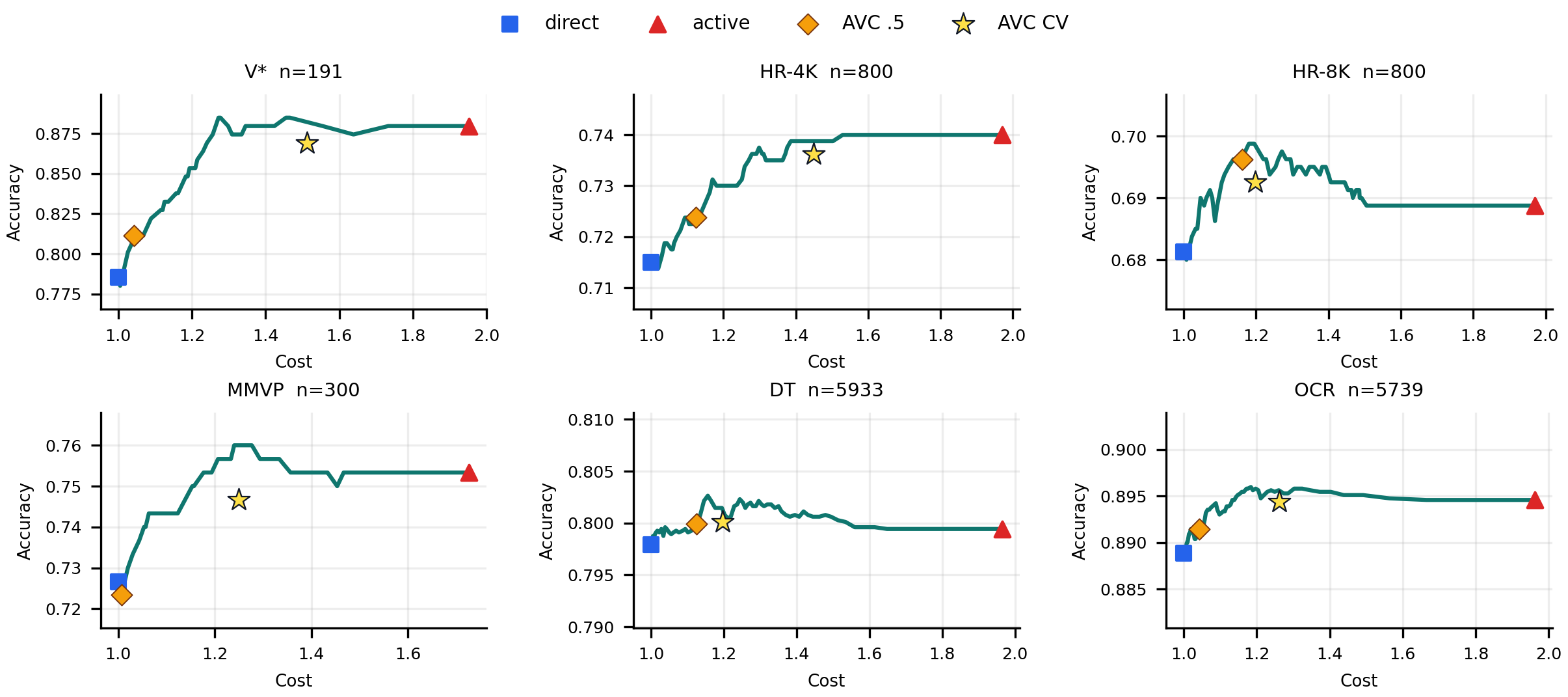}
\caption{Accuracy--cost frontiers as the confidence threshold varies. In the legend, ``AVC .5'' denotes fixed $\tau=0.5$ and ``AVC CV'' denotes target-CV; DT and OCR denote Diagram+Table and OCR\_CC. Routing approaches always-active accuracy at lower cost on V$^{\!*}$ and HR-Bench-4K, while the remaining regimes have shallow or nonmonotonic frontiers.}
\label{fig:pareto}
\end{figure*}

Figure~\ref{fig:pareto} shows steep early gains and broad near-optimal regions on V$^{\!*}$ and HR-Bench-4K, but shallow or nonmonotonic frontiers elsewhere. HR-Bench-8K peaks before maximum routing, whereas Diagram+Table and OCR\_CC are nearly flat. The plateau on favorable datasets indicates that conclusions are not tied to one finely tuned threshold, whereas weak-regime curves make aggressive routing visibly costly.

\subsection{Alternative Gate Signals}

Table~\ref{tab:gate-signals} compares top-one confidence, option entropy, and top-one-to-top-two margin under the same target-CV protocol. All three recover the same 7.33-point gain on V$^{\!*}$ and positive gains on HR-Bench-4K, though their routing rates differ. OCR\_CC is more signal-sensitive. Margin routes 8.35 percent while obtaining the strongest gain.

\begin{table}[t]
\centering
\footnotesize
\setlength{\tabcolsep}{0pt}
\begin{tabular*}{\linewidth}{@{\extracolsep{\fill}}llccccc@{}}
\toprule
Bench & Signal & Routed & $\Delta$ & Rt. & Cost & Holm \\
\midrule
\multirow{3}{*}{V$^{\!*}$}
& Top1 conf. & 85.86 & $+7.33$ & 52.36 & 1.50 & 0.2007 \\
& Entropy & 85.86 & $+7.33$ & 47.12 & 1.46 & 0.2007 \\
& Top1--2 margin & 85.86 & $+7.33$ & 48.17 & 1.47 & 0.2007 \\
\midrule
\multirow{3}{*}{HR-4K}
& Top1 conf. & 73.88 & $+2.38$ & 51.25 & 1.50 & 0.1866 \\
& Entropy & 73.75 & $+2.25$ & 49.50 & 1.48 & 0.2007 \\
& Top1--2 margin & 73.50 & $+2.00$ & 42.88 & 1.42 & 0.3517 \\
\midrule
\multirow{3}{*}{OCR\_CC}
& Top1 conf. & 89.48 & $+0.59$ & 24.78 & 1.24 & 0.3705 \\
& Entropy & 89.44 & $+0.56$ & 27.84 & 1.27 & 0.5247 \\
& Top1--2 margin & 89.61 & $+0.73$ & 8.35 & 1.08 & 0.0126 \\
\bottomrule
\end{tabular*}
\caption{Representative gate-signal ablation under the same five-fold target-CV protocol. Similar point estimates on the detail-centric benchmarks show qualitative consistency across simple uncertainty summaries, although selected routing rates differ. The complete six-benchmark table is supplementary.}
\label{tab:gate-signals}
\end{table}

After Holm correction over the complete gate-signal family, only the OCR\_CC margin remains individually significant. The similar point estimates show qualitative consistency across simple uncertainty summaries rather than establishing a universally robust gate; benchmark-specific score distributions still change the selected operating point.

\subsection{Does the Gain Come from Localization?}

Table~\ref{tab:mechanism} provides the primary attribution test. Localized reinspection exceeds repeat-original, center-crop, and random-crop controls by 1.95, 3.07, and 2.62 points, respectively, with all cluster-aware intervals excluding zero. The repeat-original comparison controls for both an additional image and a second answer opportunity, while center and random crops test generic magnification. Across four deterministic random seeds, localized accuracy remains higher on V$^{\!*}$, HR-Bench-4K, and HR-Bench-8K. The full seed table is reported with the submission artifacts.

\begin{table}[t]
\centering
\footnotesize
\setlength{\tabcolsep}{0pt}
\begin{tabular*}{\linewidth}{@{\extracolsep{\fill}}lccc@{}}
\toprule
Second view & Control acc. & $\Delta$ & Cluster 95\% CI \\
\midrule
Repeat original & 71.25 & $+1.95$ & $[0.39,3.31]$ \\
Center crop & 70.13 & $+3.07$ & $[1.62,4.36]$ \\
Random crop & 70.58 & $+2.62$ & $[1.11,4.04]$ \\
\bottomrule
\end{tabular*}
\caption{Primary cluster-aware attribution test on the predefined detail-centric family. Localized accuracy is 73.20 in every row and exceeds all matched controls. The random-crop row uses realization S0; all four realizations appear in Table~\ref{tab:random-seeds}.}
\label{tab:mechanism}
\end{table}

At the benchmark level, localization clearly helps on V$^{\!*}$ and HR-Bench-4K, ties repeat original on MMVP, and trails it slightly on Diagram+Table. The pooled result scopes the mechanism to compact, question-localizable evidence that preserves enough surrounding context for the answerer. Boundary datasets favor another pass or global context.

\subsection{Random Crop Robustness}

A single random crop can be unrepresentative, so we repeat the control with four deterministic seeds on every detail-centric benchmark. Table~\ref{tab:random-seeds} reports every realization alongside the mean. Localized reinspection remains above every random seed on V$^{\!*}$, HR-Bench-4K, and HR-Bench-8K. The first two benchmarks show a consistent positive separation. HR-Bench-8K provides directional and weaker single-benchmark evidence.

\begin{table}[t]
\centering
\footnotesize
\setlength{\tabcolsep}{0pt}
\begin{tabular*}{\linewidth}{@{\extracolsep{\fill}}lcccccc@{}}
\toprule
Bench & Active & S0 & S1 & S2 & S3 & Act.--rnd. range \\
\midrule
V$^{\!*}$ & 87.96 & 81.68 & 78.53 & 80.10 & 79.06 & $[+6.28,+9.42]$ \\
HR-4K & 74.00 & 71.75 & 70.62 & 71.50 & 72.12 & $[+1.88,+3.38]$ \\
HR-8K & 68.88 & 66.75 & 67.12 & 66.50 & 66.75 & $[+1.75,+2.38]$ \\
\bottomrule
\end{tabular*}
\caption{Robustness to four deterministic random-crop realizations (S0--S3). Localized reinspection is more accurate than every random control on all three detail-centric benchmarks.}
\label{tab:random-seeds}
\end{table}

The pooled cluster-aware active-versus-random comparison remains significant across control realizations. We retain the full seed table in the main paper because random-crop instability directly affects the matched-control claim and its attribution strength.

\subsection{Disentangling Localization from Evidence Utilization}
\label{sec:localization-source}

The original InternVL3 active pipeline mixes localization quality with crop utilization. We therefore fix InternVL3-8B as the final answerer on V$^{\!*}$ and replace only its self-predicted box with a saved Qwen2.5-VL box. Qwen provides bounding-box coordinates without answer text or scores. Geometry-matched center and random controls preserve the transferred box size and aspect ratio while changing its location.

\begin{table}[t]
\centering
\footnotesize
\setlength{\tabcolsep}{0pt}
\begin{tabular*}{\linewidth}{@{\extracolsep{\fill}}lcc@{}}
\toprule
Condition & Accuracy & $\Delta$ vs.\ direct \\
\midrule
Direct & 72.77 & 0.00 \\
Self-localized active & 72.77 & 0.00 \\
Repeat original & 73.82 & $+1.05$ \\
Geom.-matched center & 68.06 & $-4.71$ \\
Geom.-matched random & 67.02 & $-5.76$ \\
Qwen-localized crop & 83.77 & $+10.99$ \\
\bottomrule
\end{tabular*}
\caption{Localization-source intervention on V$^{\!*}$ with a fixed InternVL3 answerer. Only the second-view localization source changes. Qwen contributes box coordinates without answer text or scores.}
\label{tab:internvl-localization-source}
\end{table}

The Qwen-localized crop exceeds direct inference by 10.99 points ($p=0.0055$), repeat original by 9.95 points ($p=0.0145$), and geometry-matched center and random controls by 15.71 and 16.75 points ($p=7.3\times10^{-5}$ and $1.4\times10^{-5}$). All four comparisons remain significant after Holm correction. The fixed answerer, prompt, decoding, and sample set isolate the effect of evidence acquisition. Together with the original InternVL3 matched controls, the intervention indicates that self-localization quality is a major bottleneck for this InternVL3 pipeline on V$^{\!*}$. The complete InternVL3 benchmark-level matched-control table remains supplementary because V$^{\!*}$ supplies the localization-source intervention needed for this diagnosis.

\subsection{Whole Image and Closest Router Boundaries}

\begin{table}[t]
\centering
\footnotesize
\setlength{\tabcolsep}{0pt}
\begin{tabular*}{\linewidth}{@{\extracolsep{\fill}}lcccccc@{}}
\toprule
Bench & Direct & 2MP & Active & Ours A/C & Rv2 A/C & Rv2 Rt. \\
\midrule
V$^{\!*}$ & 78.53 & 72.77 & 87.96 & 85.86/1.50 & 86.91/1.34 & 35.08 \\
HR-4K & 71.50 & 65.12 & 74.00 & 73.88/1.50 & 73.75/1.35 & 36.62 \\
HR-8K & 68.12 & 61.00 & 68.88 & 69.00/1.23 & 69.12/1.46 & 47.50 \\
MMVP & 72.67 & 72.67 & 75.33 & 75.00/1.24 & 74.33/1.33 & 44.67 \\
\bottomrule
\end{tabular*}
\caption{Whole-image and closest-router boundary checks. 2MP is a fixed whole-image stress test with unmatched token counts. ``Ours'' is the cross-validated confidence router. ``Rv2'' denotes LazyMCoT RouterV2 with our saved direct features and reinspection backend at $\alpha=0.10$, not the full LazyMCoT pipeline. Ours/Rv2 cells report accuracy and cost; Rt. is routing rate.}
\label{tab:baselines}
\end{table}

Table~\ref{tab:baselines} addresses two alternative explanations. First, a controlled 2MP whole-image setting trails localized reinspection and serves as a larger-image stress test with unmatched token counts. Second, the released LazyMCoT RouterV2 \citep{lazymcot2026} uses our direct features and reinspection backend and reaches a competitive operating point. This is not the full LazyMCoT grounding pipeline.

The 2MP rows weaken a simple larger-image explanation. Processor accounting also shows that the default high-resolution path uses substantially more visual tokens than the 2MP stress test on HR-Bench. RouterV2 reaches similar accuracy--cost operating points to the scalar threshold, showing that the routing result is not specific to our confidence rule.

\subsection{Boundary Regimes}

MMVP and Diagram+Table expose distinct limits. On MMVP, localized and repeat original inference both reach 75.33 percent, so the gain is better interpreted as generic reconsideration than localization. On Diagram+Table, repair and harm nearly balance and repeat original slightly exceeds localized inference, consistent with crops removing global structural context.

OCR\_CC has a 0.58-point aggregate gain. In an exploratory subgroup analysis, license-plate and phone-or-address questions improve by 1.41 and 1.73 points; their union improves by 1.54 points (nominal $p=0.0016$), while the broad remainder changes by 0.26 points. We treat this as secondary evidence rather than a replacement for the predefined detail-centric test.

\section{Discussion}

\subsection{Controlled Evidence and Attribution}

Question-conditioned localization provides positive relative utility in a predefined detail-centric regime after controlling for another image, another decoding opportunity, and question-independent magnification. Repair and harm distinguish genuine correction from exchanging one set of errors for another. Repeat-original measures reconsideration, geometry controls generic magnification, and random realizations accidental crop placement; surviving all three supports a content-specific localization effect.

For Qwen2.5-VL, matched controls and the whole-image stress test address generic second-pass, arbitrary-crop, and larger-input explanations. The InternVL3 intervention asks a separate question: whether a fixed answerer benefits when only the localization source changes. Replacing its self-predicted crop with a Qwen-predicted crop improves V$^{\!*}$ accuracy, indicating that evidence acquisition and evidence use should be evaluated separately.

\subsection{Boundary Regimes and Failure Modes}

MMVP and Diagram+Table expose different boundaries. On MMVP, repeat-original matches localized reinspection, indicating generic reconsideration. On Diagram+Table, cropping can enlarge one element while removing global relations among rows, columns, legends, or diagram components. OCR\_CC is heterogeneous, with compact targeted reading benefiting more than the aggregate.

Reinspection can also fail through inaccurate boxes, excess background, omitted evidence, or nonvisual errors. A relevant crop may leave an error unresolved or overturn a correct answer, so low confidence ranks opportunities imperfectly. Small or distant evidence favors localization, whereas relational questions require preserved context; routing should therefore consider evidence scale and context dependence.

\subsection{Implications for Routing and Test Time Compute}

The desired routing score is the active-over-direct advantage, only partly captured by direct error probability. A stronger router could combine confidence with crop quality, cross-view disagreement, or a verifier. Simple uncertainty summaries are useful diagnostics but choose different operating points.

Our cost measure covers selective visual-encode allocation rather than optimized latency, FLOPs, or energy. Routing avoids many second views while retaining most available gain on V$^{\!*}$ and HR-Bench-4K. A practical extension would first estimate expected active utility and then validate the proposed crop before replacing the direct answer; end-to-end efficiency claims would additionally require caching, batching, and hardware-specific timing.

\section{Conclusion}

We studied selective visual reinspection as a controlled test-time resource for multimodal LLMs. Repair-and-harm analysis shows that low-confidence examples are enriched for useful reinspection, while matched two-view controls identify localization-specific gains in the pooled detail-centric family. A fixed-answerer intervention shows that InternVL3 benefits from Qwen-predicted crops even when its self-localized pipeline has no net gain. Reinspection can be neutral or harmful when another pass is sufficient or when cropping removes necessary global context. Its utility therefore depends on whether the acquired view supplies relevant evidence that the answerer can use without discarding essential context across diverse visual reasoning settings.

\section*{Acknowledgments}
This work was supported by the National Natural Science Foundation of China (62522510), Beijing Academy of Artificial Intelligence (BAAI), and the Tsinghua University Dushi Program.
\bibliography{references}

\clearpage
\appendix
\setcounter{secnumdepth}{2}
\section*{Supplementary Material}

\setcounter{table}{0}
\renewcommand{\thetable}{S\arabic{table}}
\setcounter{figure}{0}
\renewcommand{\thefigure}{S\arabic{figure}}

\section{Implementation and Reproducibility Details}
\label{app:implementation}

\paragraph{Scope of the additional analyses.}
The main paper preserves the submitted manuscript. Sections H onward
collect the additional experiments and updated inference, keeping their
protocols separate from the original results. The implementation
clarifications below apply when interpreting those original descriptions.

\paragraph{Confidence implementation.}
Main-paper Equation (1) defines an option-normalized score. The original
saved default runs instead used the maximum first-token probability under
the full-vocabulary softmax. The confidence figures summarize those saved
scores. Section K reports the option-normalized sensitivity alongside
scene-grouped routing, transfer, and fixed-threshold results. The score
definitions and their measurements are not interchangeable.

\paragraph{Global context and workflow illustrations.}
The original answer stage retains both original and crop. Its
Diagram+Table errors do not by themselves demonstrate physical removal
of the global image. Section L tests global-view availability directly.
Main-paper Figures 1 and 2 illustrate the workflow, not saved routing
traces. In the saved cart/dog example, direct predicts B/right and active
predicts A/left, with direct confidence 0.9953. This example is not selected
by the evaluated fixed, target-CV, or source-transfer thresholds.

\paragraph{Evaluation protocols.}
Sections A--G document the original broad evaluation and its additional
descriptive statistics. The original localized input used a relevance-specific
cue and a 5\% expanded box, while the original geometry controls used a neutral
cue and unexpanded dimensions. Those controls alone do not isolate localization.
Sections H onward report the complete clean replication, same-grounder
interventions, source-by-margin factorial, token brackets, global-view
counterfactuals, and executed routing measurements. Each experiment retains its
own direct baseline. Accuracy differences across protocols are not attributed
to one factor. Updated scene-level inference supersedes the earlier
question-ID-cluster estimates.

\paragraph{Tool assistance.}
Generative AI tools assisted manuscript editing, analysis-code development,
and source preparation.

\subsection{Models and Inference Configuration}

The primary experiments use Qwen2.5-VL-7B-Instruct as a frozen model.
The source diagnostics also use InternVL3-8B, LLaVA-OneVision-Qwen2-7B,
MiniCPM-V-4, and Phi-3.5-Vision-Instruct as frozen answerers. No weights
are updated. Table~\ref{tab:supp-config} gives the original settings.

\begin{table}[!ht]
\centering
\small
\setlength{\tabcolsep}{0pt}
\begin{tabular*}{\linewidth}{@{\extracolsep{\fill}}lc@{}}
\toprule
Setting & Value \\
\midrule
Decoding & greedy (\texttt{do\_sample=False}) \\
Answer tokens & 8 maximum \\
Localization tokens & 64 maximum \\
Precision & bfloat16 \\
Qwen crop margin & 5\% of image width/height \\
Minimum valid box area & 64 pixels \\
Maximum valid box area & 95\% of image area \\
Minimum crop extent & 2\% per image dimension \\
Minimum crop short side & 448 pixels \\
InternVL input tile & $448\times448$ \\
InternVL maximum tiles & 12 plus thumbnail \\
Hardware & A100-40GB class GPUs \\
\bottomrule
\end{tabular*}
\caption{Frozen-model inference configuration. All active and matched-control
conditions share the answer question and decoding settings. The original
second-view cue differs between localized and control inputs. The clean
replication replaces it with one neutral cue.}
\label{tab:supp-config}
\end{table}

\subsection{Prompts}

\paragraph{Direct and final-answer prompt.}
For question text \(x\) and options \(\{o_k\}\), both direct inference and
the final active answer use:
\begin{flushleft}
\small\ttfamily
[question]\\
(A) [option A]\\
(B) [option B]\\
\(\ldots\)\\
Answer with the option's letter from the given choices directly.
\end{flushleft}
V$^{\!*}$ includes two- and four-choice items. HR-Bench uses its native
option cycles, the MME-RealWorld subsets use their provided choices,
and MMVP uses two choices. The prompt contains no
ground-truth label, rationale, or dataset-specific hint.

\paragraph{Question-conditioned localization prompt.}
Qwen localization receives the original image and:
\begin{flushleft}
\small\ttfamily
Look at the image and locate the region most relevant to answering:
'[question]'. Output ONLY the bounding box as [x1, y1, x2, y2] in
absolute pixel coordinates of the original image. No other text.
\end{flushleft}
The active answer then receives the original image, the crop, and:
\begin{flushleft}
\small\ttfamily
[Original image above; zoomed-in region most relevant to the question
is shown next.]\\
{}[question and choices]
\end{flushleft}
InternVL3 uses its native \(0\)--\(1000\) grounding convention,
\texttt{<box>[[x1,y1,x2,y2]]</box>}, but the final multiple-choice
prompt is unchanged across its active and control conditions.

\subsection{Box Parsing, Cropping, and Fallback}

The Qwen parser selects the first bracketed four-integer box satisfying
\(0\leq x_1<x_2\leq W\), \(0\leq y_1<y_2\leq H\), area at least 64
pixels, and area at most \(0.95WH\). We expand each side by 5\% of the
corresponding image dimension, clip to the image, and reject crops whose
width or height is below 2\% of the image. Valid crops preserve aspect
ratio and are Lanczos-upsampled only when their short side is below 448
pixels. Invalid, empty, malformed, or out-of-range boxes fall back to
the original-image answer path and incur no crop encode.

\subsection{Matched-Control Construction}

Repeat-original supplies \((I,I)\). Center and random controls preserve
the localized crop width and height for each question; when no valid
source box exists, they use a square with side \(0.35\min(W,H)\).
Center crops place this shape at the image center. Random crops draw a
valid top-left coordinate from a pseudo-random generator seeded by
\texttt{qid:seed-suffix}. Thus each realization is deterministic and
paired sample by sample. Every crop undergoes the same 448-pixel
short-side upsampling as the localized crop.

\subsection{Option Probabilities and Gate Signals}

The direct run stores first-generated-token logits. The default confidence
\(p^*\) is the maximum next-token probability under a full-vocabulary softmax.
It is not a sum of alternative option-letter tokenizations and is not
renormalized over choices. Option entropy is computed after renormalizing
the option-letter probabilities, and the margin signal is one minus the
top-one-to-top-two option-probability gap, so larger values mean greater
uncertainty for every routing signal.

\subsection{Benchmarks and Evaluation Units}

\begin{table}[!ht]
\centering
\small
\setlength{\tabcolsep}{0pt}
\begin{tabular*}{\linewidth}{@{\extracolsep{\fill}}lcl@{}}
\toprule
Benchmark & \(n\) & Role in the study \\
\midrule
V$^{\!*}$ & 191 & localized visual detail \\
HR-Bench-4K & 800 & high-resolution detail \\
HR-Bench-8K & 800 & high-resolution detail \\
MMVP & 300 & natural-image boundary \\
Diagram+Table & 5933 & global-structure boundary \\
OCR\_CC & 5739 & heterogeneous text reading \\
\bottomrule
\end{tabular*}
\caption{Evaluation sets. V$^{\!*}$ and both HR-Bench resolutions form
the predefined detail-centric family.}
\label{tab:supp-benchmarks}
\end{table}

All accuracies use the benchmark-provided test examples and exact
multiple-choice labels. Direct, active, routed, and control methods are
joined by question identifier before paired analysis. HR-Bench-4K and
HR-Bench-8K instances with the same question identifier form one
cluster in the original analysis. Updated inference additionally joins shared
image content and option cycles, giving 151 HR scene components and 342
pooled components. V$^{\!*}$ examples each form one component.

\section{Complete Active-Utility Statistics}
\label{app:utility}

\subsection{Benchmark-Level Utility and Confidence Intervals}

Tables~\ref{tab:supp-utility} and~\ref{tab:supp-ranking} report the
benchmark-level utility, uncertainty ranking, and corrected inference
behind the main-paper summaries.

\begin{table*}[!t]
\centering
\small
\setlength{\tabcolsep}{3.5pt}
\begin{tabular*}{\textwidth}{@{\extracolsep{\fill}}lcccccccc@{}}
\toprule
Benchmark & Direct & Active & Repair & Harm & Net & Net 95\% CI & \(p\) & Holm \(p\) \\
\midrule
V$^{\!*}$ & 78.53 & 87.96 & 13.61 & 4.19 & 9.42 & [3.66, 15.18] & 0.0029 & 0.0176 \\
HR-Bench-4K & 71.50 & 74.00 & 4.50 & 2.00 & 2.50 & [0.75, 4.25] & 0.0078 & 0.0389 \\
HR-Bench-8K & 68.12 & 68.88 & 5.00 & 4.25 & 0.75 & [$-1.38$, 2.75] & 0.5614 & 1.0000 \\
MMVP & 72.67 & 75.33 & 5.67 & 3.00 & 2.67 & [$-1.00$, 6.00] & 0.1686 & 0.5059 \\
Diagram+Table & 79.79 & 79.94 & 3.47 & 3.32 & 0.15 & [$-0.51$, 0.83] & 0.6903 & 1.0000 \\
OCR\_CC & 88.88 & 89.46 & 2.81 & 2.23 & 0.58 & [$-0.02$, 1.12] & 0.0596 & 0.2384 \\
\bottomrule
\end{tabular*}
\caption{Complete always-active utility statistics. Rates and intervals
are percentage points. \(p\) is the paired McNemar test against direct;
Holm correction covers the six benchmark-level tests.}
\label{tab:supp-utility}
\end{table*}

\begin{table*}[!t]
\centering
\small
\setlength{\tabcolsep}{3.2pt}
\begin{tabular*}{\textwidth}{@{\extracolsep{\fill}}lccccccc@{}}
\toprule
Benchmark & Repair 95\% CI & Harm 95\% CI & Error AUC & Repair AUC & Repair AUCPR & Prev. & AUCPR/Prev. \\
\midrule
V$^{\!*}$ & [9.42, 18.86] & [1.57, 7.33] & 0.821 & 0.822 & 0.443 & 0.136 & 3.25 \\
HR-Bench-4K & [3.12, 6.00] & [1.00, 3.00] & 0.907 & 0.839 & 0.142 & 0.045 & 3.15 \\
HR-Bench-8K & [3.62, 6.50] & [2.88, 5.88] & 0.859 & 0.870 & 0.201 & 0.050 & 4.01 \\
MMVP & [3.33, 8.67] & [1.33, 5.00] & 0.678 & 0.771 & 0.164 & 0.057 & 2.89 \\
Diagram+Table & [3.03, 3.93] & [2.87, 3.79] & 0.833 & 0.860 & 0.137 & 0.035 & 3.94 \\
OCR\_CC & [2.42, 3.24] & [1.85, 2.61] & 0.817 & 0.903 & 0.181 & 0.028 & 6.44 \\
\bottomrule
\end{tabular*}
\caption{Complete ranking diagnostics. Error AUC ranks incorrect direct
answers using low confidence; Repair AUC and AUCPR rank direct-wrong,
active-correct events. AUCPR/Prev. normalizes average precision by event
prevalence.}
\label{tab:supp-ranking}
\end{table*}

\paragraph{Calibration.}
Main-paper Figure~3 shows the confidence distributions and representative
gate-quality diagnostics.
Expected calibration error is 0.083 on V$^{\!*}$, 0.094 on
HR-Bench-4K, and 0.130 on MMVP. These values are descriptive: routing
uses confidence for ranking and threshold selection, not as a calibrated
probability of repair. Reliability data and bin counts are stored in
\texttt{artifacts/eval/calibration\_metrics.json}.

\subsection{Complete Confidence-Bin Utility}

Table~\ref{tab:supp-confidence-bins} exposes the full distribution
behind the aggregate repair, harm, and routing results.

\begin{table*}[!t]
\centering
\small
\setlength{\tabcolsep}{0pt}
\begin{minipage}[t]{0.485\textwidth}
\centering
\begin{tabular*}{\linewidth}{@{\extracolsep{\fill}}ccccccc@{}}
\toprule
\(p^*\) range & \(n\) & Direct & Active & Repair & Harm & Net \\
\midrule
\multicolumn{7}{l}{\textbf{V$^{\!*}$}} \\
.409--.684 & 39 & 48.72 & 79.49 & 35.90 & 5.13 & 30.77 \\
.705--.924 & 38 & 68.42 & 84.21 & 21.05 & 5.26 & 15.79 \\
.931--.971 & 38 & 84.21 & 84.21 & 5.26 & 5.26 & 0.00 \\
.973--.992 & 38 & 97.37 & 97.37 & 2.63 & 2.63 & 0.00 \\
.992--1.000 & 38 & 94.74 & 94.74 & 2.63 & 2.63 & 0.00 \\
\midrule
\multicolumn{7}{l}{\textbf{HR-4K}} \\
.278--.577 & 160 & 22.50 & 30.63 & 15.00 & 6.88 & 8.12 \\
.577--.840 & 160 & 50.62 & 54.37 & 6.88 & 3.12 & 3.75 \\
.844--.969 & 160 & 84.38 & 85.00 & 0.62 & 0.00 & 0.62 \\
.969--.989 & 160 & 100.00 & 100.00 & 0.00 & 0.00 & 0.00 \\
.990--.999 & 160 & 100.00 & 100.00 & 0.00 & 0.00 & 0.00 \\
\midrule
\multicolumn{7}{l}{\textbf{HR-8K}} \\
.291--.530 & 160 & 31.25 & 40.00 & 18.12 & 9.38 & 8.75 \\
.531--.729 & 160 & 45.00 & 43.12 & 6.25 & 8.12 & $-1.88$ \\
.730--.947 & 160 & 71.25 & 68.12 & 0.62 & 3.75 & $-3.12$ \\
.949--.989 & 160 & 93.12 & 93.12 & 0.00 & 0.00 & 0.00 \\
.989--1.000 & 160 & 100.00 & 100.00 & 0.00 & 0.00 & 0.00 \\
\bottomrule
\end{tabular*}
\end{minipage}\hfill
\begin{minipage}[t]{0.485\textwidth}
\centering
\begin{tabular*}{\linewidth}{@{\extracolsep{\fill}}ccccccc@{}}
\toprule
\(p^*\) range & \(n\) & Direct & Active & Repair & Harm & Net \\
\midrule
\multicolumn{7}{l}{\textbf{MMVP}} \\
.495--.703 & 60 & 58.33 & 66.67 & 11.67 & 3.33 & 8.33 \\
.704--.834 & 60 & 65.00 & 73.33 & 11.67 & 3.33 & 8.33 \\
.835--.930 & 60 & 66.67 & 63.33 & 1.67 & 5.00 & $-3.33$ \\
.931--.989 & 60 & 86.67 & 86.67 & 3.33 & 3.33 & 0.00 \\
.989--1.000 & 60 & 86.67 & 86.67 & 0.00 & 0.00 & 0.00 \\
\midrule
\multicolumn{7}{l}{\textbf{Dgm.+Tbl.}} \\
.230--.565 & 1187 & 44.82 & 46.76 & 11.96 & 10.03 & 1.94 \\
.565--.790 & 1187 & 71.44 & 70.85 & 4.55 & 5.14 & $-0.59$ \\
.790--.907 & 1187 & 88.96 & 88.46 & 0.84 & 1.35 & $-0.51$ \\
.907--.956 & 1186 & 97.47 & 97.39 & 0.00 & 0.08 & $-0.08$ \\
.956--.999 & 1186 & 96.29 & 96.29 & 0.00 & 0.00 & 0.00 \\
\midrule
\multicolumn{7}{l}{\textbf{OCR\_CC}} \\
.233--.791 & 1148 & 64.29 & 67.68 & 11.85 & 8.45 & 3.40 \\
.792--.934 & 1148 & 89.20 & 89.11 & 1.83 & 1.92 & $-0.09$ \\
.934--.971 & 1148 & 96.08 & 95.73 & 0.35 & 0.70 & $-0.35$ \\
.971--.987 & 1148 & 96.95 & 96.86 & 0.00 & 0.09 & $-0.09$ \\
.987--1.000 & 1147 & 97.91 & 97.91 & 0.00 & 0.00 & 0.00 \\
\bottomrule
\end{tabular*}
\end{minipage}
\caption{Complete equal-count confidence-bin statistics, ordered from
lowest to highest direct confidence. Rates are percentages within each
bin.}
\label{tab:supp-confidence-bins}
\end{table*}

\section{Additional Routing Analyses}
\label{app:routing}

Main-paper Figure~5 shows the accuracy--cost frontiers. This section
provides the fixed-threshold results, fold-level statistics, complete gate
signal comparisons, threshold transfer, and harm-constrained routing.

\subsection{Fixed Threshold and Five-Fold Target CV}

The original target-CV protocol uses labels from the target benchmark and is a
calibrated diagnostic of how much utility a simple scalar can recover.
The fixed-threshold and cross-benchmark-transfer results impose stronger
deployment restrictions. Tables in this section retain the original
question-ID-fold operating points. Section~\ref{app:scene-routing} reports
the recomputed scene-grouped protocol and the five-protocol correction.

\begin{table}[!ht]
\centering
\small
\setlength{\tabcolsep}{0pt}
\begin{tabular*}{\linewidth}{@{\extracolsep{\fill}}lcccc@{}}
\toprule
Benchmark & Acc. & \(\Delta\) & Route & Cost \\
\midrule
V$^{\!*}$ & 81.15 & 2.62 & 4.19 & 1.04 \\
HR-Bench-4K & 72.38 & 0.88 & 13.00 & 1.12 \\
HR-Bench-8K & 69.63 & 1.50 & 16.50 & 1.16 \\
MMVP & 72.33 & $-0.33$ & 1.33 & 1.01 \\
Diagram+Table & 79.99 & 0.20 & 13.35 & 1.13 \\
OCR\_CC & 89.14 & 0.26 & 4.58 & 1.04 \\
\bottomrule
\end{tabular*}
\caption{Fixed \(p^*<0.5\) routing. This threshold is fixed
across benchmarks and is included as a deployment-oriented reference
point.}
\label{tab:supp-fixed-threshold}
\end{table}

\begin{table*}[!t]
\centering
\small
\setlength{\tabcolsep}{0pt}
\begin{minipage}[t]{0.485\textwidth}
\centering
\begin{tabular*}{\linewidth}{@{\extracolsep{\fill}}ccccccc@{}}
\toprule
Fold & \(\tau\) & \(n\) & Direct & Routed & Route & Cost \\
\midrule
\multicolumn{7}{l}{\textbf{V$^{\!*}$}} \\
1 & .1831 & 39 & 82.05 & 87.18 & 28.21 & 1.28 \\
2 & .0047 & 38 & 81.58 & 92.11 & 81.58 & 1.79 \\
3 & .1831 & 38 & 76.32 & 86.84 & 26.32 & 1.24 \\
4 & .0047 & 38 & 76.32 & 86.84 & 89.47 & 1.84 \\
5 & .0678 & 38 & 76.32 & 76.32 & 36.84 & 1.37 \\
\midrule
\multicolumn{7}{l}{\textbf{HR-4K}} \\
1 & .0516 & 160 & 70.62 & 72.50 & 50.62 & 1.48 \\
2 & .0516 & 160 & 73.12 & 75.62 & 56.88 & 1.56 \\
3 & .1679 & 160 & 66.88 & 66.25 & 43.75 & 1.42 \\
4 & .0516 & 160 & 75.00 & 78.75 & 51.88 & 1.50 \\
5 & .0516 & 160 & 71.88 & 76.25 & 53.12 & 1.53 \\
\midrule
\multicolumn{7}{l}{\textbf{HR-8K}} \\
1 & .4553 & 160 & 66.25 & 65.62 & 20.00 & 1.19 \\
2 & .3244 & 160 & 68.75 & 67.50 & 38.12 & 1.38 \\
3 & .5264 & 160 & 65.62 & 68.75 & 16.25 & 1.16 \\
4 & .4702 & 160 & 70.00 & 73.75 & 23.75 & 1.22 \\
5 & .4802 & 160 & 70.00 & 69.38 & 16.88 & 1.17 \\
\bottomrule
\end{tabular*}
\end{minipage}\hfill
\begin{minipage}[t]{0.485\textwidth}
\centering
\begin{tabular*}{\linewidth}{@{\extracolsep{\fill}}ccccccc@{}}
\toprule
Fold & \(\tau\) & \(n\) & Direct & Routed & Route & Cost \\
\midrule
\multicolumn{7}{l}{\textbf{MMVP}} \\
1 & .2258 & 60 & 71.67 & 71.67 & 30.00 & 1.23 \\
2 & .2123 & 60 & 70.00 & 73.33 & 36.67 & 1.30 \\
3 & .2258 & 60 & 78.33 & 81.67 & 20.00 & 1.07 \\
4 & .1337 & 60 & 76.67 & 80.00 & 46.67 & 1.33 \\
5 & .2481 & 60 & 66.67 & 68.33 & 35.00 & 1.28 \\
\midrule
\multicolumn{7}{l}{\textbf{Dgm.+Tbl.}} \\
1 & .4618 & 1187 & 79.19 & 79.11 & 18.62 & 1.18 \\
2 & .4754 & 1187 & 79.44 & 79.36 & 15.50 & 1.15 \\
3 & .3002 & 1187 & 81.13 & 80.62 & 30.08 & 1.29 \\
4 & .4743 & 1186 & 81.11 & 81.79 & 15.35 & 1.14 \\
5 & .4644 & 1186 & 78.08 & 79.51 & 18.63 & 1.18 \\
\midrule
\multicolumn{7}{l}{\textbf{OCR\_CC}} \\
1 & .2224 & 1148 & 89.63 & 91.03 & 18.73 & 1.18 \\
2 & .0924 & 1148 & 87.89 & 88.24 & 34.67 & 1.33 \\
3 & .0924 & 1148 & 89.46 & 89.63 & 32.84 & 1.31 \\
4 & .2001 & 1148 & 89.02 & 89.81 & 20.64 & 1.19 \\
5 & .2404 & 1147 & 88.40 & 88.67 & 17.00 & 1.16 \\
\bottomrule
\end{tabular*}
\end{minipage}
\caption{Fold-level top-one-confidence routing. The reported threshold
is on uncertainty \(1-p^*\); each fold is evaluated only with the
threshold selected on the other four folds.}
\label{tab:supp-routing-folds}
\end{table*}

\subsection{All Gate Signals}

Table~\ref{tab:supp-gates} applies one protocol and one correction
family to all three uncertainty summaries on every benchmark.

\begin{table*}[!t]
\centering
\small
\setlength{\tabcolsep}{0pt}
\begin{minipage}[t]{0.485\textwidth}
\centering
\begin{tabular*}{\linewidth}{@{\extracolsep{\fill}}lccccccc@{}}
\toprule
Signal & Acc. & \(\Delta\) & \(p\) & Holm \(p\) & Cost & Route & \(\tau\) range \\
\midrule
\multicolumn{8}{l}{\textbf{V$^{\!*}$}} \\
Top1 & 85.86 & 7.33 & .0125 & .2007 & 1.50 & 52.36 & .005--.183 \\
Entropy & 85.86 & 7.33 & .0125 & .2007 & 1.46 & 47.12 & .030--.476 \\
Margin & 85.86 & 7.33 & .0125 & .2007 & 1.47 & 48.17 & .009--.345 \\
\midrule
\multicolumn{8}{l}{\textbf{HR-4K}} \\
Top1 & 73.88 & 2.38 & .0110 & .1866 & 1.50 & 51.25 & .052--.168 \\
Entropy & 73.75 & 2.25 & .0153 & .2007 & 1.48 & 49.50 & .212--.635 \\
Margin & 73.50 & 2.00 & .0293 & .3517 & 1.42 & 42.88 & .097--.590 \\
\midrule
\multicolumn{8}{l}{\textbf{HR-8K}} \\
Top1 & 69.00 & 0.88 & .4011 & 1.000 & 1.23 & 23.00 & .324--.526 \\
Entropy & 68.88 & 0.75 & .4514 & 1.000 & 1.23 & 23.38 & .774--1.107 \\
Margin & 69.50 & 1.38 & .1352 & 1.000 & 1.19 & 19.12 & .727--.825 \\
\bottomrule
\end{tabular*}
\end{minipage}\hfill
\begin{minipage}[t]{0.485\textwidth}
\centering
\begin{tabular*}{\linewidth}{@{\extracolsep{\fill}}lccccccc@{}}
\toprule
Signal & Acc. & \(\Delta\) & \(p\) & Holm \(p\) & Cost & Route & \(\tau\) range \\
\midrule
\multicolumn{8}{l}{\textbf{MMVP}} \\
Top1 & 75.00 & 2.33 & .1435 & 1.000 & 1.24 & 33.67 & .134--.248 \\
Entropy & 74.67 & 2.00 & .2379 & 1.000 & 1.29 & 40.67 & .074--.557 \\
Margin & 74.67 & 2.00 & .2379 & 1.000 & 1.29 & 40.67 & .028--.490 \\
\midrule
\multicolumn{8}{l}{\textbf{Dgm.+Tbl.}} \\
Top1 & 80.08 & 0.29 & .3106 & 1.000 & 1.19 & 19.64 & .300--.475 \\
Entropy & 80.21 & 0.42 & .1776 & 1.000 & 1.28 & 29.82 & .765--.769 \\
Margin & 79.81 & 0.02 & 1.000 & 1.000 & 1.22 & 23.18 & .439--.879 \\
\midrule
\multicolumn{8}{l}{\textbf{OCR\_CC}} \\
Top1 & 89.48 & 0.59 & .0337 & .3705 & 1.24 & 24.78 & .092--.240 \\
Entropy & 89.44 & 0.56 & .0525 & .5247 & 1.27 & 27.84 & .255--.558 \\
Margin & 89.61 & 0.73 & .0007 & .0126 & 1.08 & 8.35 & .690--.700 \\
\bottomrule
\end{tabular*}
\end{minipage}
\caption{All 18 alternative-signal tests under the same target-CV
protocol. Top1 and Margin denote top-one confidence and the top-one--top-two margin. Holm correction covers the full 18-test family.}
\label{tab:supp-gates}
\end{table*}

\subsection{Cross-Benchmark Threshold Transfer}

Table~\ref{tab:supp-transfer} tests whether a threshold calibrated on
one benchmark transfers without target labels to each other benchmark.

\begin{table*}[!t]
\centering
\small
\setlength{\tabcolsep}{0pt}
\begin{minipage}[t]{0.485\textwidth}
\centering
\begin{tabular*}{\linewidth}{@{\extracolsep{\fill}}ccccccc@{}}
\toprule
Target & \(\tau\) & \(\Delta\) & Holm \(p\) & Target acc. & Route & Cost \\
\midrule
\multicolumn{7}{l}{\textbf{V$^{\!*}$}} \\
HR-4K & .817 & 2.12 & .5324 & 73.62 & 38.25 & 1.37 \\
HR-8K & .817 & 0.88 & 1.000 & 69.00 & 48.00 & 1.47 \\
MMVP & .817 & 3.33 & .7103 & 76.00 & 38.00 & 1.28 \\
Dgm.+Tbl. & .817 & 0.32 & 1.000 & 80.11 & 43.64 & 1.42 \\
OCR\_CC & .817 & 0.59 & .7409 & 89.48 & 21.90 & 1.21 \\
\midrule
\multicolumn{7}{l}{\textbf{HR-4K}} \\
V$^{\!*}$ & .948 & 9.95 & .0164 & 88.48 & 48.17 & 1.46 \\
HR-8K & .948 & 0.75 & 1.000 & 68.88 & 60.00 & 1.58 \\
MMVP & .948 & 2.33 & 1.000 & 75.00 & 63.00 & 1.45 \\
Dgm.+Tbl. & .948 & 0.15 & 1.000 & 79.94 & 75.90 & 1.73 \\
OCR\_CC & .948 & 0.63 & .7760 & 89.51 & 45.13 & 1.43 \\
\midrule
\multicolumn{7}{l}{\textbf{HR-8K}} \\
V$^{\!*}$ & .522 & 2.62 & 1.000 & 81.15 & 4.71 & 1.05 \\
HR-4K & .522 & 1.12 & 1.000 & 72.62 & 15.38 & 1.15 \\
MMVP & .522 & $-0.33$ & 1.000 & 72.33 & 1.33 & 1.01 \\
Dgm.+Tbl. & .522 & 0.42 & 1.000 & 80.21 & 15.56 & 1.15 \\
OCR\_CC & .522 & 0.31 & 1.000 & 89.20 & 5.77 & 1.05 \\
\bottomrule
\end{tabular*}
\end{minipage}\hfill
\begin{minipage}[t]{0.485\textwidth}
\centering
\begin{tabular*}{\linewidth}{@{\extracolsep{\fill}}ccccccc@{}}
\toprule
Target & \(\tau\) & \(\Delta\) & Holm \(p\) & Target acc. & Route & Cost \\
\midrule
\multicolumn{7}{l}{\textbf{MMVP}} \\
V$^{\!*}$ & .775 & 7.33 & .0381 & 85.86 & 23.04 & 1.21 \\
HR-4K & .775 & 2.12 & .4842 & 73.62 & 35.25 & 1.34 \\
HR-8K & .775 & 1.12 & 1.000 & 69.25 & 44.50 & 1.44 \\
Dgm.+Tbl. & .775 & 0.30 & 1.000 & 80.09 & 38.31 & 1.36 \\
OCR\_CC & .775 & 0.70 & .2605 & 89.58 & 18.99 & 1.18 \\
\midrule
\multicolumn{7}{l}{\textbf{Dgm.+Tbl.}} \\
V$^{\!*}$ & .526 & 2.62 & 1.000 & 81.15 & 4.71 & 1.05 \\
HR-4K & .526 & 1.25 & 1.000 & 72.75 & 16.00 & 1.15 \\
HR-8K & .526 & 1.75 & .8712 & 69.88 & 19.62 & 1.19 \\
MMVP & .526 & 0.00 & 1.000 & 72.67 & 1.67 & 1.01 \\
OCR\_CC & .526 & 0.35 & 1.000 & 89.23 & 5.94 & 1.06 \\
\midrule
\multicolumn{7}{l}{\textbf{OCR\_CC}} \\
V$^{\!*}$ & .778 & 7.33 & .0381 & 85.86 & 23.04 & 1.21 \\
HR-4K & .778 & 2.00 & .7033 & 73.50 & 35.38 & 1.34 \\
HR-8K & .778 & 1.12 & 1.000 & 69.25 & 44.75 & 1.44 \\
MMVP & .778 & 3.00 & .9318 & 75.67 & 32.33 & 1.23 \\
Dgm.+Tbl. & .778 & 0.29 & 1.000 & 80.08 & 38.56 & 1.37 \\
\bottomrule
\end{tabular*}
\end{minipage}
\caption{Complete 30-cell cross-benchmark threshold transfer. Holm
correction covers all source--target tests. Transfer is reliably
significant only for three targets into V$^{\!*}$.}
\label{tab:supp-transfer}
\end{table*}

\subsection{Empirical Harm-Constrained Routing}

For each repeated split, candidate thresholds whose calibration harm
exceeds budget \(\epsilon\) are excluded; among feasible candidates we
maximize calibration accuracy and break ties by lower cost. This is an
empirical selection rule and supplies no finite-sample harm guarantee.

\begin{table*}[!t]
\centering
\small
\setlength{\tabcolsep}{0pt}
\begin{minipage}[t]{0.485\textwidth}
\centering
\begin{tabular*}{\linewidth}{@{\extracolsep{\fill}}cccccccc@{}}
\toprule
Budget & \(\Delta\) & Harm & Repair & Route & Cost & Viol. & \(\tau\) \\
\midrule
\multicolumn{8}{l}{\textbf{V$^{\!*}$}} \\
1\% & 2.27 & 0.88 & 3.16 & 8.89 & 1.09 & 46.0 & .000 \\
2\% & 7.19 & 1.82 & 9.01 & 28.63 & 1.27 & 41.0 & .817 \\
5\% & 8.87 & 2.34 & 11.22 & 43.06 & 1.41 & 8.5 & .904 \\
\midrule
\multicolumn{8}{l}{\textbf{HR-4K}} \\
1\% & 0.81 & 1.12 & 1.92 & 14.61 & 1.14 & 48.0 & .483 \\
2\% & 1.79 & 1.71 & 3.50 & 33.46 & 1.32 & 28.5 & .700 \\
5\% & 1.92 & 1.91 & 3.83 & 41.35 & 1.40 & 0.0 & .833 \\
\midrule
\multicolumn{8}{l}{\textbf{HR-8K}} \\
1\% & 0.66 & 1.05 & 1.70 & 7.90 & 1.08 & 35.5 & .406 \\
2\% & 1.04 & 1.74 & 2.77 & 15.40 & 1.15 & 30.0 & .476 \\
5\% & 0.89 & 2.06 & 2.95 & 18.37 & 1.18 & 1.0 & .521 \\
\bottomrule
\end{tabular*}
\end{minipage}\hfill
\begin{minipage}[t]{0.485\textwidth}
\centering
\begin{tabular*}{\linewidth}{@{\extracolsep{\fill}}cccccccc@{}}
\toprule
Budget & \(\Delta\) & Harm & Repair & Route & Cost & Viol. & \(\tau\) \\
\midrule
\multicolumn{8}{l}{\textbf{MMVP}} \\
1\% & 1.82 & 1.11 & 2.93 & 24.13 & 1.17 & 51.5 & .727 \\
2\% & 2.19 & 1.32 & 3.51 & 31.27 & 1.22 & 12.0 & .775 \\
5\% & 2.19 & 1.64 & 3.82 & 35.32 & 1.25 & 0.5 & .775 \\
\midrule
\multicolumn{8}{l}{\textbf{Dgm.+Tbl.}} \\
1\% & 0.03 & 0.57 & 0.60 & 4.24 & 1.04 & 18.5 & .377 \\
2\% & 0.30 & 1.60 & 1.90 & 15.35 & 1.15 & 12.5 & .528 \\
5\% & 0.25 & 1.93 & 2.18 & 20.16 & 1.19 & 0.0 & .536 \\
\midrule
\multicolumn{8}{l}{\textbf{OCR\_CC}} \\
1\% & 0.39 & 0.91 & 1.30 & 7.18 & 1.07 & 41.5 & .557 \\
2\% & 0.50 & 1.59 & 2.09 & 18.56 & 1.18 & 17.5 & .760 \\
5\% & 0.52 & 1.67 & 2.19 & 21.30 & 1.20 & 0.0 & .767 \\
\bottomrule
\end{tabular*}
\end{minipage}
\caption{Empirical harm-constrained routing over repeated calibration/test
splits. The threshold column gives the median. Viol. is the percentage of test splits exceeding the stated
harm budget.}
\label{tab:supp-harm-router}
\end{table*}

The complete unique-threshold trajectories underlying the main
accuracy--cost figure are generated directly from the paired JSONL files
by \url{scripts/plot_publication_data_figures.py}. The machine-readable
fold, transfer, and harm-selection outputs are
\url{artifacts/eval/pre_review_experiment_pack.json} and
\url{artifacts/eval/risk_controlled_router.json}.

\section{Full Matched-Control Results}
\label{app:controls}

Table~\ref{tab:supp-controls} retains the original benchmark-level control
comparisons. These descriptive results have the cue and geometry differences
identified in Section A. Section~\ref{app:clean} supplies the primary clean
attribution tests on the complete original cohort.

\begin{table*}[!t]
\centering
\small
\setlength{\tabcolsep}{2.0pt}
\begin{tabular*}{\textwidth}{@{\extracolsep{\fill}}lcccccccccc@{}}
\toprule
Benchmark & Active & Repeat & \(\Delta_R\) & \(p_R\) & Center & \(\Delta_C\) & \(p_C\) & Random & \(\Delta_U\) & \(p_U\) \\
\midrule
V$^{\!*}$ & 87.96 & 79.58 & 8.38 & .0090 & 79.58 & 8.38 & .0113 & 81.68 & 6.28 & .0730 \\
HR-4K & 74.00 & 71.88 & 2.12 & .0363 & 71.75 & 2.25 & .0175 & 71.75 & 2.25 & .0175 \\
HR-8K & 68.88 & 68.62 & 0.25 & .9088 & 66.25 & 2.62 & .0275 & 66.75 & 2.12 & .0639 \\
MMVP & 75.33 & 75.33 & 0.00 & 1.000 & 70.67 & 4.67 & .0436 & 72.00 & 3.33 & .1325 \\
Dgm.+Tbl. & 79.94 & 80.47 & $-0.52$ & .1558 & 79.89 & 0.05 & .9220 & 80.08 & $-0.13$ & .7345 \\
OCR\_CC & 89.46 & 88.64 & 0.82 & .0099 & 87.91 & 1.55 & $1.1{\times}10^{-6}$ & 87.91 & 1.55 & $1.8{\times}10^{-6}$ \\
\bottomrule
\end{tabular*}
\caption{Benchmark-level matched controls and raw paired McNemar tests.}
\label{tab:supp-controls}
\end{table*}

Holm-adjusted \(p\)-values for repeat/center/random respectively are
V$^{\!*}$ (.1447/.1586/.5116), HR-4K (.3634/.2279/.2279),
HR-8K (1/.3029/.5116), MMVP (1/.3920/.7950), Diagram+Table
(.7950/1/1), and OCR\_CC (.1485/\(2.1{\times}10^{-5}\)/
\(3.0{\times}10^{-5}\)).

\paragraph{Updated inference for the original outputs.}
With 342 scene components, the original localized-minus-repeat, center, and
random differences are 1.95, 3.07, and 2.62 points. Their CIs are
\([0.21,3.72]\), \([1.28,4.90]\), and \([1.13,4.24]\), with Holm-adjusted
\(p=0.0334\), \(0.00105\), and \(0.00110\) in the three-test family.
Clustering addresses dependence but does not repair input confounding.
The clean replication is the primary evidence for attribution.

\paragraph{Seed-level paired tests.}
For V$^{\!*}$, base/S1/S2/S3 random controls yield active-minus-random
deltas of 6.28/9.42/7.85/8.90, paired \(p\)-values of
.0730/.0039/.0237/.0095, and discordant \(b/c\) counts of
25/13, 27/9, 27/12, and 28/11. For HR-4K, the corresponding values are
2.25/3.38/2.50/1.88, .0175/.0004/.0078/.0400, and
35/17, 41/14, 36/16, and 31/16. For HR-8K, they are
2.12/1.75/2.38/2.12, .0639/.1405/.0370/.0675, and
46/29, 46/32, 47/28, and 47/30. The corresponding accuracies appear
in main-paper Table~5.

The original analysis used 1,000 ordinary bootstrap draws, 500 cluster
bootstrap draws, and 1,000 cluster sign assignments. Updated scene-level
analyses use 10,000 bootstrap draws and 20,000 sign assignments, with exact
enumeration when there are at most 17 nonzero clusters. The fixed analysis
seed is 20261025. Each sign applies to a scene-summed paired difference.

\section{InternVL3 Diagnostics}
\label{app:internvl}

\subsection{Original Self-Localized Pipeline}

Table~\ref{tab:supp-internvl-original} separates the original
InternVL3 active result from generic second-view and crop controls.

\begin{table*}[!t]
\centering
\small
\setlength{\tabcolsep}{2.2pt}
\begin{tabular*}{\textwidth}{@{\extracolsep{\fill}}lccccccccc@{}}
\toprule
Benchmark & Direct & Active & \(p_D\) & Repeat & \(\Delta_R/p_R\) & Center & \(\Delta_C/p_C\) & Random & \(\Delta_U/p_U\) \\
\midrule
V$^{\!*}$ & 72.77 & 72.77 & 1.000 & 73.82 & $-1.05/.8642$ & 65.45 & $7.33/.0201$ & 65.45 & $7.33/.0385$ \\
HR-4K & 70.00 & 71.25 & .3584 & 68.62 & $2.62/.0572$ & 69.75 & $1.50/.2760$ & 65.50 & $5.75/1.4{\times}10^{-5}$ \\
HR-8K & 59.25 & 60.62 & .2997 & 60.38 & $.25/.9345$ & 58.75 & $1.87/.2786$ & 55.75 & $4.87/.0033$ \\
MMVP & 78.67 & 77.33 & .3438 & 77.33 & $.00/1.000$ & 79.33 & $-2.00/.2863$ & 80.00 & $-2.67/.1338$ \\
\bottomrule
\end{tabular*}
\caption{Complete original InternVL3 self-localized matched controls.
\(p_D\) compares Active with Direct; other \(p\)-values compare Active
with the named control.}
\label{tab:supp-internvl-original}
\end{table*}

\paragraph{Corrected pooled inference.}
The original InternVL aggregation helper was superseded after joining raw
predictions and shared scenes. Across 1,791 questions in 342 components,
active accuracy is 66.67\%, compared with 65.49\% repeat, 64.38\% center,
and 61.14\% random. The paired differences are 1.17, 2.29, and 5.53 points,
with scene CIs \([-1.43,3.80]\), \([-0.83,5.39]\), and \([2.89,8.13]\).
Holm-adjusted \(p\)-values are 0.4129, 0.3098, and 0.00015 in the
three-test family. Only the random comparison is established by this family.

\subsection{Qwen-Box Localization-Source Intervention}

This historical diagnostic uses Qwen boxes expanded by 10\%, while its
self-localized reference used 5\%. It is not an isolated source contrast.
Section~\ref{app:source-factorial} reports the equal-margin factorial.
Qwen boxes are saved once from the Qwen active run, expanded by 10\% for
this diagnostic, and supplied to InternVL3. InternVL3 remains the final
answerer in all rows. Geometry-matched center and random controls retain
each expanded box's width, height, and aspect ratio while moving its
location.

\begin{table}[!ht]
\centering
\small
\setlength{\tabcolsep}{0pt}
\begin{tabular*}{\linewidth}{@{\extracolsep{\fill}}lcc@{}}
\toprule
Qwen-box comparison & \(p\) & Holm \(p\) \\
\midrule
Versus Direct & .005486 & .010973 \\
Versus Repeat & .014454 & .014454 \\
Versus Center & \(7.33{\times}10^{-5}\) & .000220 \\
Versus Random & \(1.40{\times}10^{-5}\) & \(5.61{\times}10^{-5}\) \\
\bottomrule
\end{tabular*}
\caption{Historical V$^{\!*}$ transferred-crop comparisons (\(n=191\)).
Main-paper Table~6 reports the accuracies. Here the raw and adjusted tests
complete that result. The diagnostic uses 10\% external crops, with center
and random controls matched to their geometry. Equal-margin source tests
are reported separately. The four displayed tests form one Holm family.}
\label{tab:supp-internvl-source}
\end{table}

The complete records are
\url{internvl3_vstar_active_qwenbbox_m010.jsonl},
\url{internvl3_vstar_control_qwenbbox_m010_center_crop.final.jsonl}, and
\url{internvl3_vstar_control_qwenbbox_m010_random_crop.final.jsonl}
under \texttt{artifacts/eval/}. Each row records the question identifier,
gold and predicted answer, crop source, coordinate convention, margin,
and whether a valid crop was encoded.

\begin{figure*}[p]
\centering
\includegraphics[width=\textwidth]{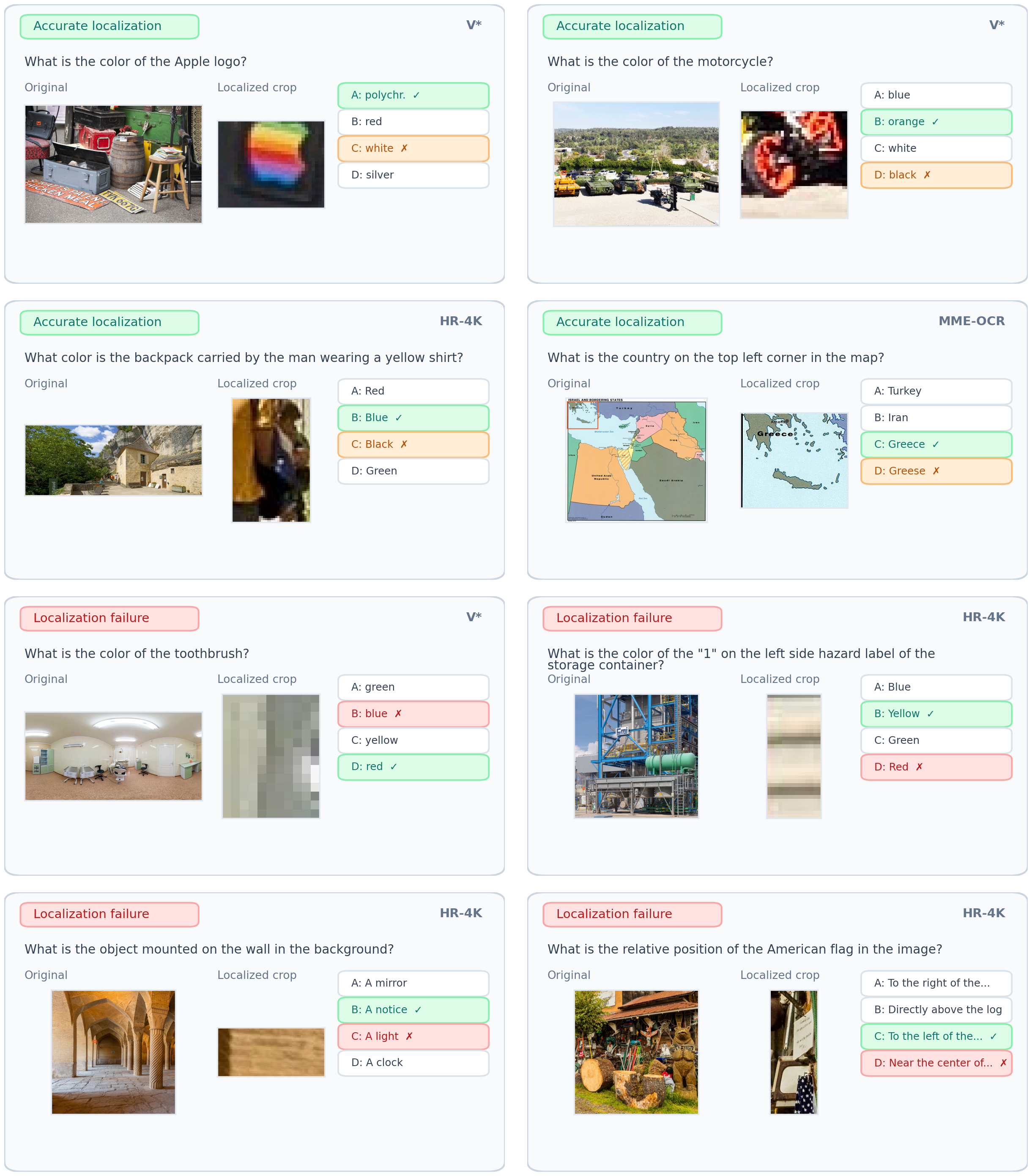}
\caption{Eight paired qualitative cases. The first two rows show
accurate localization that repairs an incorrect direct answer. The last
two rows show localization failures that overturn a correct direct
answer. The failures include wrong or uninformative crops and crops that
omit the reference object required by a relational question. Each panel
shows the predicted box, the corresponding crop without the box overlay,
and all four answer options. Green marks the correct answer, orange an
incorrect direct answer, and red an incorrect active answer. ``Polychr.''
abbreviates ``polychromatic.''}
\label{fig:supp-boundaries}
\end{figure*}

\paragraph{Artifact map.}
\label{app:artifacts}
Tables are computed from paired JSONL predictions. The experiment
pack stores utility, routing, controls, and random seeds;
\url{risk_controlled_router.json} stores harm-budget splits; the two
\url{INTERNVL3_*CONTROLS.json} files store cross-backbone diagnostics;
and the RouterV2, token-accounting, and latency artifacts store the
remaining boundary and compute analyses. Evaluation scripts parse boxes,
generate controls, run paired tests, select thresholds, and render
Figure~\ref{fig:supp-boundaries}.

\section{Compute and RouterV2 Details}
\label{app:compute}

\subsection{Visual-Token and Runtime Audits}

Tables~\ref{tab:supp-tokens} and~\ref{tab:supp-runtime} report visual-token
allocation and measured runtime. Main-paper Table~7 reports the Direct,
2MP, and Active accuracies for the whole-image stress test.

\begin{table}[!ht]
\centering
\small
\setlength{\tabcolsep}{0pt}
\begin{tabular*}{\linewidth}{@{\extracolsep{\fill}}lcccc@{}}
\toprule
Setting & V$^{\!*}$ & MMVP & HR-4K & HR-8K \\
\midrule
Direct .5MP & 604.5 & 64.0 & 621.2 & 617.1 \\
Direct 2MP & 2504.8 & 64.0 & 2501.3 & 2513.3 \\
Direct default & 4471.8 & 64.0 & 14971.6 & 16224.3 \\
Active default & 4834.9 & 344.4 & 15930.5 & 17402.4 \\
Active/direct & 1.1 & 5.4 & 1.1 & 1.1 \\
2MP/active & 0.5 & 0.4 & 0.2 & 0.1 \\
\bottomrule
\end{tabular*}
\caption{Mean merged visual-token estimates from Qwen2.5-VL
\texttt{smart\_resize} with factor 28. Default processing already uses
far more tokens than the nominal 2MP setting on HR-Bench. The 2MP
condition consequently differs in token count and compute.}
\label{tab:supp-tokens}
\end{table}

\paragraph{Paired tests for the 2MP comparison.}
For the accuracies in main-paper Table~7, the Active-minus-2MP gains
are 15.18, 8.88, 7.88, and 2.67 points on V$^{\!*}$, HR-Bench-4K,
HR-Bench-8K, and MMVP, respectively. The first three paired
\(p\)-values are \(5.7{\times}10^{-5}\), \(9.3{\times}10^{-10}\), and
\(3.1{\times}10^{-7}\). These comparisons use the historical 2MP
stress-test protocol. Section~\ref{app:executed-resources} reports the
additional token-bracket and executed-pipeline measurements.

\begin{table}[!ht]
\centering
\footnotesize
\setlength{\tabcolsep}{0pt}
\begin{tabular*}{\linewidth}{@{\extracolsep{\fill}}lcc@{}}
\toprule
Benchmark & Direct sec./sample & Active sec./sample \\
\midrule
V$^{\!*}$ & 1.33 & 3.00 \\
HR-Bench-4K & 4.80 & 8.74 \\
\bottomrule
\end{tabular*}
\caption{Limited A100-40GB wall-clock audit from complete
standalone logs. Values include Python and I/O overhead and are not
optimized serving latency.}
\label{tab:supp-runtime}
\end{table}

The original proxy counts additional crop encoding and omits other calls.
The displayed standalone-log timings are historical throughput measurements,
not the complete executed-pipeline timings. Section~\ref{app:executed-resources}
adds the latter measurements and nominal model-side FLOPs. Neither study
establishes optimized serving latency or attributable energy consumption.

\subsection{LazyMCoT RouterV2 Boundary}

We extract the public CORE5 direct-pass features and apply the released
LazyMCoT RouterV2 decision boundary to our saved direct/active outputs.
The active branch is always our reinspection backend. This condition is
therefore \emph{LazyMCoT RouterV2 + Our Reinspection Backend}. The full
GRACE + SAM3 collaborative-grounding pipeline lies outside this
evaluation.

\begin{table*}[!t]
\small
\setlength{\tabcolsep}{0pt}
\begin{minipage}[t]{0.485\textwidth}
\centering
\begin{tabular*}{\linewidth}{@{\extracolsep{\fill}}cccccc@{}}
\toprule
\(\alpha\) & Routed & \(\Delta\) & \(p\) & Cost & Route \\
\midrule
\multicolumn{6}{l}{\textbf{V$^{\!*}$}} \\
.00 & 87.96 & 9.42 & .0029 & 1.77 & 81.68 \\
.05 & 87.43 & 8.90 & .0015 & 1.41 & 43.46 \\
.10 & 86.91 & 8.38 & .0025 & 1.34 & 35.08 \\
.20 & 84.82 & 6.28 & .0169 & 1.26 & 26.70 \\
\midrule
\multicolumn{6}{l}{\textbf{HR-4K}} \\
.00 & 74.00 & 2.50 & .0078 & 1.74 & 75.88 \\
.05 & 73.88 & 2.38 & .0110 & 1.42 & 43.50 \\
.10 & 73.75 & 2.25 & .0133 & 1.35 & 36.62 \\
.20 & 73.12 & 1.62 & .0660 & 1.29 & 30.12 \\
\bottomrule
\end{tabular*}
\end{minipage}\hfill
\begin{minipage}[t]{0.485\textwidth}
\centering
\begin{tabular*}{\linewidth}{@{\extracolsep{\fill}}cccccc@{}}
\toprule
\(\alpha\) & Routed & \(\Delta\) & \(p\) & Cost & Route \\
\midrule
\multicolumn{6}{l}{\textbf{HR-8K}} \\
.00 & 68.88 & 0.75 & .5614 & 1.78 & 80.12 \\
.05 & 69.00 & 0.88 & .4767 & 1.52 & 54.12 \\
.10 & 69.12 & 1.00 & .3961 & 1.46 & 47.50 \\
.20 & 69.50 & 1.38 & .2074 & 1.39 & 40.38 \\
\midrule
\multicolumn{6}{l}{\textbf{MMVP}} \\
.00 & 75.33 & 2.67 & .1686 & 1.64 & 85.67 \\
.05 & 75.33 & 2.67 & .1153 & 1.39 & 52.67 \\
.10 & 74.33 & 1.67 & .3323 & 1.33 & 44.67 \\
.20 & 73.67 & 1.00 & .5811 & 1.24 & 33.00 \\
\bottomrule
\end{tabular*}
\end{minipage}
\caption{Complete RouterV2 \(\alpha\) sweep on the four
available benchmarks. The sweep positions the scalar router relative
to the reinspection backend studied here.}
\label{tab:supp-routerv2}
\end{table*}

\section{Boundary Regimes and Qualitative Examples}
\label{app:boundaries}

\subsection{MMVP and Diagram+Table}

Table~\ref{tab:supp-controls} contains the complete matched controls.
The main paper's \emph{Boundary Regimes} subsection discusses the MMVP
and Diagram+Table results. The global-view interventions in Section~\ref{app:context}
separately test the availability and ordering of the original image.

\subsection{OCR\_CC Category Decomposition}

Table~\ref{tab:supp-ocr} gives category-level accuracy and paired
repair--harm statistics, including the targeted union.

\begin{table*}[!t]
\small
\setlength{\tabcolsep}{0pt}
\begin{tabular*}{\textwidth}{@{\extracolsep{\fill}}lcccccccc@{}}
\toprule
Category & \(n\) & Direct & Active & Repair & Harm & \(\Delta\) & \(p\) & Repeat \\
\midrule
Advertising/product & 1558 & 87.93 & 88.32 & 3.47 & 3.08 & 0.39 & .6208 & 88.06 \\
Book/map/poster & 1555 & 89.90 & 90.10 & 2.44 & 2.25 & 0.19 & .8151 & 89.65 \\
Text recognition & 1198 & 87.65 & 87.81 & 2.92 & 2.75 & 0.17 & .9036 & 87.06 \\
License plate & 851 & 89.42 & 90.83 & 2.23 & 0.82 & 1.41 & .0290 & 89.54 \\
Phone/address & 577 & 90.47 & 92.20 & 2.60 & 0.87 & 1.73 & .0414 & 89.43 \\
\midrule
Targeted union & 1428 & 89.85 & 91.39 & 2.38 & 0.84 & 1.54 & .0016 & 89.50 \\
Broad remainder & 4311 & 88.56 & 88.82 & 2.95 & 2.69 & 0.26 & .5213 & 88.36 \\
\bottomrule
\end{tabular*}
\caption{OCR\_CC decomposition. The targeted union is license
plate plus phone/address. Active versus repeat-original \(p\)-values are
.0003 for the targeted union and .2440 for the broad remainder.}
\label{tab:supp-ocr}
\end{table*}

\section{Complete Clean Matched-Control Replication}
\label{app:clean}

The original controls differ from localized inference in their second-view
cue and physical crop dimensions. The clean replication holds both fixed
on the entire original detail-centric cohort. All 191 V$^{\!*}$, 800 HR-4K,
and 800 HR-8K questions remain, including native HR option orderings.
The saved Qwen boxes are fixed. No new localization, margin selection,
seed selection, or correctness-based filtering is performed.
Table~\ref{tab:new-clean-accuracy} reports every condition.

\begin{evidencetable}
\centering
\small
\setlength{\tabcolsep}{0pt}
\begin{tabular*}{\linewidth}{@{\extracolsep{\fill}}lcccc@{}}
\toprule
Condition & V$^{\!*}$ & HR-4K & HR-8K & Pooled \\
\midrule
$n$ & 191 & 800 & 800 & 1791 \\
Scenes & 191 & 151 & 151 & 342 \\
Direct & 79.06 & 71.12 & 67.38 & 70.30 \\
Local. & 89.53 & 72.00 & 65.88 & 71.13 \\
Repeat & 78.01 & 61.00 & 68.00 & 65.94 \\
Masked & 78.01 & 61.38 & 68.00 & 66.11 \\
Center & 76.96 & 72.00 & 63.62 & 68.79 \\
Rnd. mean & 78.01 & 70.91 & 65.47 & 69.24 \\
\bottomrule
\end{tabular*}
\captionof{table}{Complete clean replication. Masked repeat uses the localized invalid-box fallback policy. Random mean averages four fixed positions per question. HR scene components are shared across resolutions.}
\label{tab:new-clean-accuracy}
\end{evidencetable}

\subsection{Inputs and Geometry}

Each two-image answer uses the same neutral second-view cue,
\begin{flushleft}\small\ttfamily
[A second visual view is shown next.]
\end{flushleft}
The question, choices, native chat template, greedy eight-token decoding,
and frozen Qwen2.5-VL-7B-Instruct answerer are identical across conditions.
The inference seed is 20261025, with batch size one and bfloat16 precision.
Center and all four random crops retain the actual expanded localized
width and height. Per-question checks verify physical dimensions,
processor grids, and post-expansion text/token hashes. The crops are
extracted from unannotated original pixels. An overlay appears only in
the explanatory figure, never in a model input.

Center places the matched rectangle at the image center. Random positions
are drawn from the valid top-left-coordinate range using a metadata-only
seed containing the study, benchmark family, question ID, and realization.
Paired HR resolutions use the same random uniforms at their native sizes.
All four realizations are evaluated. Invalid localized crops, geometry
controls, and masked repeats fall back to the fresh direct input. Always
repeat supplies two originals regardless of source validity. Thus both
repeat policies are visible without excluding invalid localization.

There are 1,734 valid sources and 57 invalid sources among 1,791 questions.
Identical deterministic inputs can reuse one generated answer with an
explicit provenance alias. The nine semantic conditions give 16,119
records, not 16,119 independent examples. After completion, 216 fixed
condition-level checks with preprocessing and feature caches disabled
reproduce every raw answer and input trace. Throughput from the cached
accuracy run is not used as a latency measurement.

\subsection{Primary and Benchmark-Level Inference}

The primary estimand is localized accuracy minus each control on all
1,791 questions. Bootstrap and sign-flip units are the 342 connected
scenes. The four pooled contrasts share a Holm family
(Table~\ref{tab:new-clean-pooled}). Benchmark-level contrasts form a
separate twelve-test family (Table~\ref{tab:new-clean-benchmark}).
Intervals are pointwise and all tests are two-sided. Correction is
within each stated family, without a project-wide error-rate guarantee.
The protocol was fixed before these new predictions but followed
inspection of the earlier study. It is an adaptive replication using
existing public test questions.

\begin{evidencetable}
\centering
\small
\setlength{\tabcolsep}{0pt}
\begin{tabular*}{\linewidth}{@{\extracolsep{\fill}}lcccc@{}}
\toprule
Comparison & $\Delta$ & 95\% CI & $p$ & Holm \\
\midrule
Pooled/Repeat & 5.19 & [2.54, 7.88] & 0.00010 & 0.00040 \\
Pooled/Masked & 5.03 & [2.42, 7.68] & 0.00010 & 0.00040 \\
Pooled/Center & 2.35 & [0.63, 4.23] & 0.01150 & 0.01520 \\
Pooled/Rnd. mean & 1.90 & [0.52, 3.40] & 0.00760 & 0.01520 \\
\bottomrule
\end{tabular*}
\captionof{table}{Four pooled primary localized-minus-control tests. Each displayed group has its own Holm family. Intervals and differences are percentage points.}
\label{tab:new-clean-pooled}
\end{evidencetable}

\begin{evidencetable}
\centering
\small
\setlength{\tabcolsep}{0pt}
\begin{tabular*}{\linewidth}{@{\extracolsep{\fill}}lcccc@{}}
\toprule
Comparison & $\Delta$ & 95\% CI & $p$ & Holm \\
\midrule
V$^{\!*}$/Repeat & 11.52 & [5.24, 17.80] & 0.00050 & 0.00400 \\
V$^{\!*}$/Masked & 11.52 & [5.24, 17.80] & 0.00050 & 0.00400 \\
V$^{\!*}$/Center & 12.57 & [6.28, 18.85] & 0.00030 & 0.00270 \\
V$^{\!*}$/Rnd. mean & 11.52 & [5.76, 17.28] & 0.00015 & 0.00150 \\
HR-4K/Repeat & 11.00 & [6.47, 15.64] & 0.00005 & 0.00060 \\
HR-4K/Masked & 10.62 & [6.25, 15.16] & 0.00005 & 0.00060 \\
HR-4K/Center & 0.00 & [-2.73, 2.68] & 1.0000 & 1.0000 \\
HR-4K/Rnd. mean & 1.09 & [-0.77, 3.24] & 0.31493 & 1.0000 \\
HR-8K/Repeat & -2.12 & [-5.37, 1.28] & 0.25139 & 1.0000 \\
HR-8K/Masked & -2.12 & [-5.37, 1.28] & 0.25139 & 1.0000 \\
HR-8K/Center & 2.25 & [-0.37, 4.92] & 0.11564 & 0.69387 \\
HR-8K/Rnd. mean & 0.41 & [-1.59, 2.50] & 0.72076 & 1.0000 \\
\bottomrule
\end{tabular*}
\captionof{table}{Twelve benchmark-level localized-minus-control tests. Each displayed group has its own Holm family. Intervals and differences are percentage points.}
\label{tab:new-clean-benchmark}
\end{evidencetable}

The pooled advantage survives all four primary controls. Benchmark-level
effects are heterogeneous. V$^{\!*}$ exceeds every control, HR-4K ties
center, and HR-8K has a negative localized-minus-repeat estimate. The
clean direct comparison is a different estimand. Its pooled repair and
harm counts are 91 and 76, with a 0.84-point net gain and an interval
including zero (Table~\ref{tab:new-clean-utility}). This distinction
prevents a control-surviving localization contribution from being
mistaken for significant aggregate improvement over direct inference.

\begin{evidencetable}
\centering
\small
\setlength{\tabcolsep}{0pt}
\begin{tabular*}{\linewidth}{@{\extracolsep{\fill}}lcccc@{}}
\toprule
Benchmark & Repair/Harm & $\Delta$ & 95\% CI & Holm \\
\midrule
V$^{\!*}$ & 28/8 & 10.47 & [4.71, 16.23] & 0.00460 \\
HR-4K & 33/26 & 0.88 & [-1.66, 3.73] & 1.0000 \\
HR-8K & 30/42 & -1.50 & [-4.70, 1.54] & 1.0000 \\
Pooled & 91/76 & 0.84 & [-1.09, 2.83] & 1.0000 \\
\bottomrule
\end{tabular*}
\captionof{table}{Clean active versus fresh direct. Repair and harm are counts, not rates. The four utility tests form one Holm family.}
\label{tab:new-clean-utility}
\end{evidencetable}

\subsection{Random Realizations and Validity Sensitivity}

Table~\ref{tab:new-clean-seeds} gives all random accuracies, and
Table~\ref{tab:new-clean-seed-tests} reports all sixteen per-realization
contrasts. The primary mean-random comparison pools repeated binary
outcomes with their original scene labels. It does not round fractional
correctness or treat realizations as independent examples. Although the
mean-random primary contrast is significant, no pooled individual-seed
contrast survives the larger sixteen-test family.

\begin{evidencetable}
\centering
\small
\setlength{\tabcolsep}{0pt}
\begin{tabular*}{\linewidth}{@{\extracolsep{\fill}}lccccc@{}}
\toprule
Benchmark & S0 & S1 & S2 & S3 & Mean \\
\midrule
V$^{\!*}$ & 79.06 & 75.92 & 78.01 & 79.06 & 78.01 \\
HR-4K & 70.62 & 71.00 & 71.25 & 70.75 & 70.91 \\
HR-8K & 65.50 & 66.88 & 64.75 & 64.75 & 65.47 \\
Pooled & 69.24 & 69.68 & 69.07 & 68.96 & 69.24 \\
\bottomrule
\end{tabular*}
\captionof{table}{All clean random-crop realizations. These positions are fixed by metadata-only seeds. Repeated crops do not increase the number of independent scenes.}
\label{tab:new-clean-seeds}
\end{evidencetable}

\begin{evidencetable}
\centering
\small
\setlength{\tabcolsep}{0pt}
\begin{tabular*}{\linewidth}{@{\extracolsep{\fill}}lcccc@{}}
\toprule
Comparison & $\Delta$ & 95\% CI & $p$ & Holm \\
\midrule
V$^{\!*}$/S0 & 10.47 & [4.19, 16.75] & 0.00135 & 0.01755 \\
V$^{\!*}$/S1 & 13.61 & [7.33, 19.90] & 0.00010 & 0.00160 \\
V$^{\!*}$/S2 & 11.52 & [5.24, 17.80] & 0.00055 & 0.00825 \\
V$^{\!*}$/S3 & 10.47 & [4.71, 16.23] & 0.00080 & 0.01120 \\
HR-4K/S0 & 1.38 & [-0.67, 3.63] & 0.26469 & 1.0000 \\
HR-4K/S1 & 1.00 & [-1.05, 3.32] & 0.44013 & 1.0000 \\
HR-4K/S2 & 0.75 & [-1.53, 3.29] & 0.62632 & 1.0000 \\
HR-4K/S3 & 1.25 & [-0.57, 3.33] & 0.27144 & 1.0000 \\
HR-8K/S0 & 0.38 & [-1.64, 2.55] & 0.81531 & 1.0000 \\
HR-8K/S1 & -1.00 & [-3.19, 1.12] & 0.42803 & 1.0000 \\
HR-8K/S2 & 1.12 & [-1.29, 3.68] & 0.43043 & 1.0000 \\
HR-8K/S3 & 1.12 & [-1.11, 3.55] & 0.40108 & 1.0000 \\
Pooled/S0 & 1.90 & [0.46, 3.41] & 0.01065 & 0.11714 \\
Pooled/S1 & 1.45 & [-0.05, 3.02] & 0.06925 & 0.62322 \\
Pooled/S2 & 2.07 & [0.41, 3.86] & 0.01880 & 0.18799 \\
Pooled/S3 & 2.18 & [0.65, 3.80] & 0.00725 & 0.08700 \\
\bottomrule
\end{tabular*}
\captionof{table}{All sixteen localized-minus-individual-random comparisons, corrected together. Pooled individual-seed tests do not survive this family, despite the significant four-random-mean primary contrast.}
\label{tab:new-clean-seed-tests}
\end{evidencetable}

The valid-source sensitivity in Table~\ref{tab:new-clean-valid} conditions
on localization validity, not correctness. It is secondary because
conditioning changes the population and omits acquisition failures.
All primary analyses retain the full cohort.

\begin{evidencetable}
\centering
\small
\setlength{\tabcolsep}{0pt}
\begin{tabular*}{\linewidth}{@{\extracolsep{\fill}}lcccc@{}}
\toprule
Comparison & $\Delta$ & 95\% CI & $p$ & Holm \\
\midrule
Masked & 5.19 & [2.51, 7.95] & 0.00035 & 0.00105 \\
Center & 2.42 & [0.61, 4.37] & 0.01055 & 0.01650 \\
Rnd. mean & 1.96 & [0.52, 3.52] & 0.00825 & 0.01650 \\
\bottomrule
\end{tabular*}
\captionof{table}{Valid-source pooled sensitivity on 1,734 questions in 331 scenes. Holm correction covers these three secondary contrasts. This subset does not replace the full-cohort primary result.}
\label{tab:new-clean-valid}
\end{evidencetable}

\section{Question Conditioning and Object-Level Controls}
\label{app:question-conditioning}

Uniform random positions test generic magnification, but a question-blind
selector can still prefer plausible foreground objects. We therefore use
an image-only Faster R-CNN ResNet-50-FPN-v2 detector and a question-blind
version of the same Qwen grounder. Neither receives the question, choices,
answer, or target annotations. Four fixed detector realizations are
evaluated. Full controls use the selected region's extent. Shape controls
retain the question-conditioned crop dimensions at the blind location.
Table~\ref{tab:new-foreground} reports the complete eight-test family.
On V$^{\!*}$, all four alternatives trail question-conditioned crops.
These results concern the tested selectors and do not establish
superiority to every possible question-independent proposal method.

\begin{evidencetable}
\centering
\small
\setlength{\tabcolsep}{0pt}
\begin{tabular*}{\linewidth}{@{\extracolsep{\fill}}lcccc@{}}
\toprule
Benchmark/control & $\Delta$ & 95\% CI & $p$ & Holm \\
\midrule
V$^{\!*}$/obj. full & 11.39 & [5.76, 17.02] & 0.00020 & 0.00160 \\
V$^{\!*}$/obj. shape & 10.60 & [5.24, 16.10] & 0.00035 & 0.00245 \\
V$^{\!*}$/blind full & 10.99 & [4.71, 17.28] & 0.00145 & 0.00810 \\
V$^{\!*}$/blind shape & 9.95 & [4.19, 15.71] & 0.00135 & 0.00810 \\
HR-4K/obj. full & 1.62 & [-2.35, 5.49] & 0.45903 & 0.97195 \\
HR-4K/obj. shape & 2.00 & [-1.66, 5.71] & 0.32398 & 0.97195 \\
HR-4K/blind full & 1.50 & [-2.27, 5.26] & 0.60724 & 0.97195 \\
HR-4K/blind shape & 3.00 & [-0.52, 6.70] & 0.17957 & 0.71826 \\
\bottomrule
\end{tabular*}
\captionof{table}{Complete object-level and same-Qwen-grounder blind comparisons. Eight tests across V* and HR-4K form one family. Detector conditions average four realizations.}
\label{tab:new-foreground}
\end{evidencetable}

\subsection{HR Same-Grounder Intervention}

Both HR query and blind boxes are generated by InternVL3-8B. The study
contains all 200 original HR-4K questions, 177 raw image files, and 151
connected scenes. There are 200 query-grounding calls and 177 blind-image
calls. The grounder receives
\begin{flushleft}\small\ttfamily
Please provide the bounding box coordinate of the region this sentence
describes: <ref>[reference]</ref>
\end{flushleft}
The query reference is the question stem with trailing punctuation removed.
The blind reference is exactly ``the most visually salient foreground object
in the image.'' Both use the same parser, accepting fractions or legal
thousand-scale coordinates with each extent greater than five normalized
units. Both receive a 5\% image-relative margin and clipping. Blind shape
uses query dimensions at the raw blind-box center. It requires both boxes
to be valid and otherwise uses the original-only fallback.
The blind result is reused only for questions sharing that image.
The answerers remain fixed and use the same final question and options.
Tables~\ref{tab:new-hr-blind} and~\ref{tab:new-hr-blind-tests} give all
conditions and six primary contrasts.

\begin{evidencetable}
\centering
\small
\setlength{\tabcolsep}{0pt}
\begin{tabular*}{\linewidth}{@{\extracolsep{\fill}}lcccc@{}}
\toprule
Answerer & Query & Blind & Shape & Repeat \\
\midrule
LLaVA & 51.00 & 39.50 & 42.00 & 49.00 \\
MiniCPM & 66.00 & 62.50 & 60.50 & 61.50 \\
Phi & 52.00 & 42.50 & 44.00 & 41.50 \\
\bottomrule
\end{tabular*}
\captionof{table}{HR-4K same-grounder intervention on 200 questions in 151 scenes. Both query-conditioned and question-blind boxes come from InternVL3-8B. Shape controls retain query dimensions at blind locations.}
\label{tab:new-hr-blind}
\end{evidencetable}

\begin{evidencetable}
\centering
\small
\setlength{\tabcolsep}{0pt}
\begin{tabular*}{\linewidth}{@{\extracolsep{\fill}}lcccc@{}}
\toprule
Comparison & $\Delta$ & 95\% CI & $p$ & Holm \\
\midrule
LLaVA/full & 11.50 & [5.34, 17.73] & 0.00060 & 0.00300 \\
LLaVA/shape & 9.00 & [3.50, 14.63] & 0.00365 & 0.01367 \\
MiniCPM/full & 3.50 & [-0.96, 8.10] & 0.19544 & 0.19544 \\
MiniCPM/shape & 5.50 & [2.30, 9.19] & 0.00342 & 0.01367 \\
Phi/full & 9.50 & [4.52, 14.84] & 0.00045 & 0.00270 \\
Phi/shape & 8.00 & [2.86, 13.40] & 0.00565 & 0.01367 \\
\bottomrule
\end{tabular*}
\captionof{table}{Six primary HR query-minus-blind tests with a common grounder. Holm correction covers both blind controls for all three answerers.}
\label{tab:new-hr-blind-tests}
\end{evidencetable}

Query boxes are valid for 143 of 200 questions. Blind boxes are valid for
127 question-weighted cases, corresponding to 114 of 177 image files.
The full-population effect therefore combines acquisition validity and
selected content. The both-valid subset contains 100 questions in 85
scenes. Its unadjusted sensitivities appear in
Table~\ref{tab:new-hr-both-valid}. For shape matching, raw scene-level
\(p\)-values are 0.0742, 0.0391, and 0.0412 for LLaVA, MiniCPM, and Phi.
These subset tests are distinct from the significant full-population
family and are not substituted for it.

\begin{evidencetable}
\centering
\small
\setlength{\tabcolsep}{0pt}
\begin{tabular*}{\linewidth}{@{\extracolsep{\fill}}lccc@{}}
\toprule
Comparison & $\Delta$ & 95\% CI & Raw $p$ \\
\midrule
LLaVA/full & 14.00 & [4.85, 23.40] & 0.00910 \\
LLaVA/shape & 10.00 & [0.00, 20.00] & 0.07425 \\
MiniCPM/full & 5.00 & [-1.98, 12.24] & 0.26685 \\
MiniCPM/shape & 7.00 & [1.90, 13.00] & 0.03906 \\
Phi/full & 14.00 & [6.48, 22.00] & 0.00090 \\
Phi/shape & 10.00 & [1.94, 18.37] & 0.04120 \\
\bottomrule
\end{tabular*}
\captionof{table}{Unadjusted both-valid sensitivity on 100 questions in 85 scenes. This post-acquisition subset separates some content differences from validity changes but does not identify all source effects.}
\label{tab:new-hr-both-valid}
\end{evidencetable}

The complementary HR geometry study matches center and four random
controls to the InternVL query boxes themselves
(Table~\ref{tab:new-hr-geometry}). Query crops exceed mean random for all
three answerers, while center contrasts remain inconclusive. Thus
question-conditioned acquisition has useful relative effects on HR, but
the data do not establish a universally superior crop source or a
uniform advantage over every geometry control.

\begin{evidencetable}
\centering
\small
\setlength{\tabcolsep}{0pt}
\begin{tabular*}{\linewidth}{@{\extracolsep{\fill}}lcccc@{}}
\toprule
Comparison & $\Delta$ & 95\% CI & $p$ & Holm \\
\midrule
LLaVA/Center & 4.00 & [-0.52, 8.82] & 0.15344 & 0.30688 \\
LLaVA/Rnd. mean & 8.62 & [4.15, 13.45] & 0.00055 & 0.00275 \\
MiniCPM/Center & 3.50 & [0.00, 7.11] & 0.09229 & 0.27686 \\
MiniCPM/Rnd. mean & 4.88 & [1.70, 8.33] & 0.00575 & 0.02300 \\
Phi/Center & 4.00 & [-1.00, 9.05] & 0.16949 & 0.30688 \\
Phi/Rnd. mean & 9.75 & [5.17, 14.68] & 0.00010 & 0.00060 \\
\bottomrule
\end{tabular*}
\captionof{table}{InternVL-source HR controls matched to its own geometry. The six source-minus-center/random-mean tests share one Holm family. All center comparisons remain inconclusive.}
\label{tab:new-hr-geometry}
\end{evidencetable}

\subsection{Same-Image Question Shuffle}

The shuffle diagnostic uses 18 distinct HR-4K images with usable boxes for
multiple questions. A target question and its donor question refer to
byte-identical image content. Thirty-nine question IDs and four native
option cycles yield 156 option instances per condition, with three
conditions and 468 answer records. The independent unit remains the
image. Own-question crops reach 53.21\%, shuffled-question crops 51.28\%,
and shape-matched shuffled crops 58.33\%. The two scene sign-flip
\(p\)-values are 0.7832 and 0.3740, with Holm values 0.7832 and 0.7480.
This small experiment detects no question-specific effect. It does not
establish equivalence, and it does not replace the larger blind and
object-level interventions.

\section{Cross-Answerer Sources and Crop Framing}
\label{app:cross-answerer}

\subsection{Models and Coordinate Conventions}

The added frozen answerers use the official checkpoints
\texttt{llava-hf/llava-onevision-qwen2-7b-ov-hf},
\texttt{openbmb/MiniCPM-V-4}, and
\texttt{microsoft/Phi-3.5-vision-instruct}.
Their pinned revisions are
\url{0d50680527681998e456c7b78950205bedd8a068},
\url{6f69a8235885be89608f3a71ffd40695b379e1e7}, and
\url{12b77fb40b63a2c73c68243d3f767aab688a1b2a}, respectively.
Each uses its native image processor and chat template, bfloat16,
greedy decoding, at most 64 grounding tokens, and at most eight answer
tokens. Phi uses \texttt{num\_crops=4} for every condition. LLaVA and
MiniCPM retain their checkpoint-native preprocessing defaults.
Sources contribute coordinates only. Original image access,
question/options, final prompt, and decoding remain fixed within each
answerer. The study covers 191 V$^{\!*}$ and 200 HR-4K questions.

Normalized outputs in \([0,1]\) are interpreted as fractions. Otherwise,
the requested \([0,1000]\) convention is converted to native image
coordinates. Decimal coordinates are accepted. Validity checks enforce
positive extent, at least 64 raw pixels, and at most 95\% image area.
The same 5\% image-relative expansion, clipping, and minimum short side
are applied across sources. Invalid boxes fall back to original-only
answering and remain in the cohort. A fractional-unit parser amendment
was applied uniformly before the final native-unit matrix, whose full
outputs are reported here. Formatting validity and target coverage are
measured separately. The original added-model self-grounding instruction is
\begin{flushleft}\small\ttfamily
Look at the image and locate the region most relevant to answering:
'[question]'. Output ONLY the bounding box as [x1, y1, x2, y2], using integer
coordinates from 0 to 1000 relative to the original image. No other text.
\end{flushleft}

\subsection{Complete Source and Control Matrix}

Table~\ref{tab:new-source-matrix} gives every source and generic control.
The six primary Qwen-source-minus-self tests span three answerers and
two benchmarks (Table~\ref{tab:new-source-tests}). V$^{\!*}$ effects
survive this correction for all three models. HR source rankings differ.
Qwen-source-versus-repeat/center/random contrasts form a separate
eighteen-test family (Table~\ref{tab:new-source-control-tests}).

\begin{evidencetable}
\centering
\small
\setlength{\tabcolsep}{0pt}
\begin{tabular*}{\linewidth}{@{\extracolsep{\fill}}lccc@{}}
\toprule
Condition & LLaVA & MiniCPM & Phi \\
\midrule
V$^{\!*}$/Direct & 50.26 & 66.49 & 42.93 \\
V$^{\!*}$/Self & 45.55 & 68.06 & 41.36 \\
V$^{\!*}$/Qwen & 74.35 & 80.63 & 71.20 \\
V$^{\!*}$/InternVL & 56.02 & 71.20 & 53.40 \\
V$^{\!*}$/Repeat & 54.45 & 70.16 & 41.36 \\
V$^{\!*}$/Center & 36.13 & 67.02 & 43.46 \\
V$^{\!*}$/Random & 36.65 & 66.49 & 42.41 \\
HR-4K/Direct & 45.00 & 57.00 & 42.00 \\
HR-4K/Self & 41.00 & 59.50 & 44.00 \\
HR-4K/Qwen & 43.50 & 63.00 & 43.00 \\
HR-4K/InternVL & 51.00 & 66.00 & 52.00 \\
HR-4K/Repeat & 49.00 & 61.50 & 41.50 \\
HR-4K/Center & 43.50 & 61.50 & 46.50 \\
HR-4K/Random & 40.50 & 61.50 & 38.50 \\
\bottomrule
\end{tabular*}
\captionof{table}{Complete added-model source matrix at a common 5\% margin. Center and random in this matrix match Qwen-source geometry. Native self-geometry controls are tested separately.}
\label{tab:new-source-matrix}
\end{evidencetable}

\begin{evidencetable}
\centering
\small
\setlength{\tabcolsep}{0pt}
\begin{tabular*}{\linewidth}{@{\extracolsep{\fill}}lcccc@{}}
\toprule
Comparison & $\Delta$ & 95\% CI & $p$ & Holm \\
\midrule
LLaVA/V$^{\!*}$ & 28.80 & [21.99, 36.13] & 0.00005 & 0.00030 \\
LLaVA/HR-4K & 2.50 & [-5.03, 10.05] & 0.60387 & 1.0000 \\
MiniCPM/V$^{\!*}$ & 12.57 & [5.76, 19.37] & 0.00055 & 0.00220 \\
MiniCPM/HR-4K & 3.50 & [-1.52, 8.59] & 0.24524 & 0.73571 \\
Phi/V$^{\!*}$ & 29.84 & [21.99, 37.70] & 0.00005 & 0.00030 \\
Phi/HR-4K & -1.00 & [-6.40, 4.35] & 0.85576 & 1.0000 \\
\bottomrule
\end{tabular*}
\captionof{table}{All six primary Qwen-source-minus-self tests, with one Holm family across three models and two benchmarks.}
\label{tab:new-source-tests}
\end{evidencetable}

\begin{evidencetable}
\centering
\small
\setlength{\tabcolsep}{0pt}
\begin{tabular*}{\linewidth}{@{\extracolsep{\fill}}lcccc@{}}
\toprule
Comparison & $\Delta$ & 95\% CI & $p$ & Holm \\
\midrule
LLaVA/V$^{\!*}$/Rep. & 19.90 & [13.09, 27.23] & 0.00005 & 0.00090 \\
LLaVA/V$^{\!*}$/Ctr. & 38.22 & [30.89, 46.07] & 0.00005 & 0.00090 \\
LLaVA/V$^{\!*}$/Rnd. & 37.70 & [30.37, 45.03] & 0.00005 & 0.00090 \\
LLaVA/HR-4K/Rep. & -5.50 & [-11.65, 1.00] & 0.12714 & 1.0000 \\
LLaVA/HR-4K/Ctr. & 0.00 & [-6.19, 6.35] & 1.0000 & 1.0000 \\
LLaVA/HR-4K/Rnd. & 3.00 & [-1.93, 7.92] & 0.33698 & 1.0000 \\
MiniCPM/V$^{\!*}$/Rep. & 10.47 & [4.19, 16.75] & 0.00160 & 0.01600 \\
MiniCPM/V$^{\!*}$/Ctr. & 13.61 & [6.81, 20.94] & 0.00060 & 0.00660 \\
MiniCPM/V$^{\!*}$/Rnd. & 14.14 & [7.85, 20.94] & 0.00015 & 0.00180 \\
MiniCPM/HR-4K/Rep. & 1.50 & [-2.58, 5.85] & 0.64997 & 1.0000 \\
MiniCPM/HR-4K/Ctr. & 1.50 & [-2.96, 6.00] & 0.66492 & 1.0000 \\
MiniCPM/HR-4K/Rnd. & 1.50 & [-2.60, 5.69] & 0.64432 & 1.0000 \\
Phi/V$^{\!*}$/Rep. & 29.84 & [21.99, 37.70] & 0.00005 & 0.00090 \\
Phi/V$^{\!*}$/Ctr. & 27.75 & [19.37, 36.13] & 0.00005 & 0.00090 \\
Phi/V$^{\!*}$/Rnd. & 28.80 & [20.94, 36.65] & 0.00005 & 0.00090 \\
Phi/HR-4K/Rep. & 1.50 & [-3.61, 6.80] & 0.70766 & 1.0000 \\
Phi/HR-4K/Ctr. & -3.50 & [-9.42, 2.48] & 0.32443 & 1.0000 \\
Phi/HR-4K/Rnd. & 4.50 & [-0.93, 9.94] & 0.14789 & 1.0000 \\
\bottomrule
\end{tabular*}
\captionof{table}{All eighteen Qwen-source-minus-generic-control tests in one secondary Holm family.}
\label{tab:new-source-control-tests}
\end{evidencetable}

The center/random controls in the complete matrix match Qwen geometry.
We additionally match center/random controls to each model's own boxes
(Table~\ref{tab:new-self-geometry-tests}). This prevents a source's
geometry from being silently reassigned when interpreting content effects.
Self-source performance can be limited by box validity, size, selected
location, or their interaction with the answerer.

\begin{evidencetable}
\centering
\small
\setlength{\tabcolsep}{0pt}
\begin{tabular*}{\linewidth}{@{\extracolsep{\fill}}lcccc@{}}
\toprule
Comparison & $\Delta$ & 95\% CI & $p$ & Holm \\
\midrule
LLaVA/V$^{\!*}$/center & 0.00 & [-3.14, 3.14] & 1.0000 & 1.0000 \\
LLaVA/V$^{\!*}$/random & 0.52 & [-3.14, 4.19] & 1.0000 & 1.0000 \\
LLaVA/HR-4K/center & -3.00 & [-6.63, 0.51] & 0.17957 & 1.0000 \\
LLaVA/HR-4K/random & -1.00 & [-3.55, 1.46] & 0.68750 & 1.0000 \\
MiniCPM/V$^{\!*}$/center & -0.52 & [-4.19, 2.62] & 1.0000 & 1.0000 \\
MiniCPM/V$^{\!*}$/random & 1.57 & [-1.57, 4.71] & 0.50781 & 1.0000 \\
MiniCPM/HR-4K/center & 1.00 & [-2.63, 4.74] & 0.79053 & 1.0000 \\
MiniCPM/HR-4K/random & -0.50 & [-4.12, 3.02] & 1.0000 & 1.0000 \\
Phi/V$^{\!*}$/center & -1.57 & [-6.81, 3.66] & 0.70401 & 1.0000 \\
Phi/V$^{\!*}$/random & -3.14 & [-8.38, 2.09] & 0.32928 & 1.0000 \\
Phi/HR-4K/center & -5.00 & [-10.26, 0.00] & 0.08625 & 1.0000 \\
Phi/HR-4K/random & 4.00 & [0.00, 8.21] & 0.09615 & 1.0000 \\
\bottomrule
\end{tabular*}
\captionof{table}{Self-source versus its own geometry-matched center/random controls. These twelve tests form a separate secondary Holm family.}
\label{tab:new-self-geometry-tests}
\end{evidencetable}

\subsection{Equal-Margin Source Factorial}
\label{app:source-factorial}

The historical InternVL comparison uses a 10\% external margin and a 5\%
self margin. The new factorial evaluates both sources at both margins
for both original answerers on all 191 V$^{\!*}$ and 200 HR-4K questions.
Its 3,128 semantic records and 128 cache-disabled checks cover all cells.
The source family has eight tests, the margin family eight tests, and
the interaction family four tests. Each family is corrected separately.
All cells and comparisons appear in
Tables~\ref{tab:new-factorial}--\ref{tab:new-factorial-interaction}.

\begin{evidencetable}
\centering
\small
\setlength{\tabcolsep}{0pt}
\begin{tabular*}{\linewidth}{@{\extracolsep{\fill}}lccccc@{}}
\toprule
Answerer & Bench & Q5 & I5 & Q10 & I10 \\
\midrule
Qwen & V$^{\!*}$ & 89.53 & 80.10 & 88.48 & 78.01 \\
Qwen & HR-4K & 72.50 & 73.50 & 74.50 & 74.00 \\
InternVL & V$^{\!*}$ & 82.72 & 74.35 & 83.77 & 74.35 \\
InternVL & HR-4K & 63.00 & 70.50 & 75.00 & 72.50 \\
\bottomrule
\end{tabular*}
\captionof{table}{Complete source-by-margin factorial. Every cell is reported. Margins are fractions of the original image width and height, applied equally to both sources. Q and I denote Qwen and InternVL sources.}
\label{tab:new-factorial}
\end{evidencetable}

\begin{evidencetable}
\centering
\small
\setlength{\tabcolsep}{0pt}
\begin{tabular*}{\linewidth}{@{\extracolsep{\fill}}lcccc@{}}
\toprule
Comparison & $\Delta$ & 95\% CI & $p$ & Holm \\
\midrule
Qwen/V$^{\!*}$/05\% & 9.42 & [3.66, 15.18] & 0.00210 & 0.01470 \\
Qwen/V$^{\!*}$/10\% & 10.47 & [4.71, 16.23] & 0.00045 & 0.00360 \\
Qwen/HR-4K/05\% & -1.00 & [-4.69, 2.55] & 0.79053 & 1.0000 \\
Qwen/HR-4K/10\% & 0.50 & [-2.84, 3.70] & 1.0000 & 1.0000 \\
InternVL/V$^{\!*}$/05\% & 8.38 & [1.57, 15.71] & 0.03210 & 0.16049 \\
InternVL/V$^{\!*}$/10\% & 9.42 & [2.62, 16.23] & 0.00755 & 0.04530 \\
InternVL/HR-4K/05\% & -7.50 & [-14.15, -0.99] & 0.04285 & 0.17139 \\
InternVL/HR-4K/10\% & 2.50 & [-2.45, 7.58] & 0.42578 & 1.0000 \\
\bottomrule
\end{tabular*}
\captionof{table}{All eight equal-margin Qwen-minus-InternVL source tests in one Holm family.}
\label{tab:new-factorial-source}
\end{evidencetable}

\begin{evidencetable}
\centering
\small
\setlength{\tabcolsep}{0pt}
\begin{tabular*}{\linewidth}{@{\extracolsep{\fill}}lcccc@{}}
\toprule
Comparison & $\Delta$ & 95\% CI & $p$ & Holm \\
\midrule
Qwen/V$^{\!*}$/Qwen & -1.05 & [-4.71, 2.62] & 0.79053 & 1.0000 \\
Qwen/V$^{\!*}$/InternVL & -2.09 & [-4.71, 0.00] & 0.21875 & 1.0000 \\
Qwen/HR-4K/Qwen & 2.00 & [-1.55, 5.76] & 0.42395 & 1.0000 \\
Qwen/HR-4K/InternVL & 0.50 & [-2.08, 3.09] & 1.0000 & 1.0000 \\
InternVL/V$^{\!*}$/Qwen & 1.05 & [-3.14, 5.24] & 0.80362 & 1.0000 \\
InternVL/V$^{\!*}$/InternVL & 0.00 & [-4.19, 4.19] & 1.0000 & 1.0000 \\
InternVL/HR-4K/Qwen & 12.00 & [5.83, 18.56] & 0.00045 & 0.00360 \\
InternVL/HR-4K/InternVL & 2.00 & [-1.02, 5.21] & 0.34375 & 1.0000 \\
\bottomrule
\end{tabular*}
\captionof{table}{All eight 10\%-minus-5\% margin tests in a separate Holm family. The final comparison label names the box source.}
\label{tab:new-factorial-margin}
\end{evidencetable}

\begin{evidencetable}
\centering
\small
\setlength{\tabcolsep}{0pt}
\begin{tabular*}{\linewidth}{@{\extracolsep{\fill}}lcccc@{}}
\toprule
Comparison & $\Delta$ & 95\% CI & $p$ & Holm \\
\midrule
Qwen/V$^{\!*}$ & 1.05 & [-3.14, 5.24] & 0.80362 & 1.0000 \\
Qwen/HR-4K & 1.50 & [-2.13, 5.37] & 0.60724 & 1.0000 \\
InternVL/V$^{\!*}$ & 1.05 & [-4.19, 6.28] & 0.84586 & 1.0000 \\
InternVL/HR-4K & 10.00 & [3.30, 16.98] & 0.00785 & 0.03140 \\
\bottomrule
\end{tabular*}
\captionof{table}{All four source-by-margin interactions, corrected together. The estimand is the Qwen-minus-InternVL contrast at 10\% minus the same contrast at 5\%.}
\label{tab:new-factorial-interaction}
\end{evidencetable}

For InternVL on HR, increasing the Qwen-source margin raises accuracy by
12 points, while the corresponding self-source change is 2 points.
The 10-point interaction survives correction. Equal-margin HR source
contrasts themselves remain inconclusive. On V$^{\!*}$, Qwen-source
effects persist at both margins for the Qwen answerer, while the
InternVL answerer passes the source family at 10\% but not at 5\%.
The complete factorial is reported without selecting one favorable margin.

\subsection{Official Target-Box Diagnostics}

Ground-truth regions are accessed only after inference. Raw-box mean IoU
on V$^{\!*}$ is 0.301 for Qwen and 0.036 for InternVL. At a common 5\%
margin, every target is at least half covered on 129 of 191 Qwen crops
and 63 of 191 InternVL crops. Mean actual crop areas are 1.94\% and
11.29\% of the image. At 10\%, the corresponding half-coverage rates
are 72.77\% and 42.93\%, with mean areas 5.22\% and 15.05\%.
All-population coverage includes invalid boxes as zero coverage.
Coverage and area are diagnostic associations, not independent evidence
that a single intrinsic model capability mediates every source effect.

\section{Scene-Grouped Routing and Transfer}
\label{app:scene-routing}

Scene components join exact image identity, repeated option cycles, and
verified paired HR resolutions. The original HR folds already kept
matching question IDs together. The updated split additionally joins all
questions connected through the same scene. It has 151 HR components and
342 pooled detail-centric components. All questions remain in the score,
and larger scenes retain their original question-weighted contribution.
Scene bootstrap resamples components and recomputes the question-weighted
mean. Sign-flips apply to component-summed paired outcomes.

Table~\ref{tab:new-scene-routing} contains all five protocols on the
original backend. Target-CV is supervised calibration. The option-normalized
variant tests score definition. Transfer selects on other benchmark
families and excludes the target family, preventing the paired HR
resolution from supplying target labels. All five point estimates and
pointwise intervals are positive, but none passes the five-test Holm
family. The ratio sometimes described as 95\% gain retention is 38 net
extra correct transfer answers divided by 40 in the original target-CV.
It does not use the recomputed scene-CV denominator of 30.

\begin{evidencetable}
\centering
\small
\setlength{\tabcolsep}{0pt}
\begin{tabular*}{\linewidth}{@{\extracolsep{\fill}}lcc@{}}
\toprule
Protocol & Acc. & Route \\
\midrule
Fixed 0.5 & 72.08 & 13.62 \\
Transfer/all & 72.86 & 36.91 \\
Transfer/detail & 72.75 & 40.70 \\
Scene CV & 72.42 & 37.02 \\
Option-norm. CV & 72.59 & 35.18 \\
\bottomrule
\end{tabular*}
\captionof{table}{All five original-backend operating points. Accuracy and routing rate are percentages.}
\label{tab:new-scene-operating}
\end{evidencetable}
\begin{evidencetable}
\centering
\small
\setlength{\tabcolsep}{0pt}
\begin{tabular*}{\linewidth}{@{\extracolsep{\fill}}lcccc@{}}
\toprule
Comparison & $\Delta$ & 95\% CI & $p$ & Holm \\
\midrule
Fixed 0.5 & 1.34 & [0.32, 2.40] & 0.01635 & 0.06950 \\
Transfer/all & 2.12 & [0.46, 3.87] & 0.01390 & 0.06950 \\
Transfer/detail & 2.01 & [0.33, 3.76] & 0.02360 & 0.06950 \\
Scene CV & 1.68 & [0.11, 3.26] & 0.04225 & 0.06950 \\
Option-norm. CV & 1.84 & [0.32, 3.39] & 0.02270 & 0.06950 \\
\bottomrule
\end{tabular*}
\captionof{table}{Original-backend routing under complete scene dependence. Direct accuracy is 70.74\%. Five protocols form one Holm family. Target CV uses target labels, while transfer excludes the target benchmark family.}
\label{tab:new-scene-routing}
\end{evidencetable}

\subsection{All Saved Sources on Added Answerers}

Tables~\ref{tab:new-routing-llava}--\ref{tab:new-routing-phi} retain all
36 exploratory fixed/transfer tests across three answerers, two
benchmarks, and three box sources. The correction covers all 36 tests.
Some large gains require high routing rates. For example, MiniCPM with
InternVL-source transfer routes 94.5\% on HR-4K. Its positive gain does
not establish strong selectivity. External-source accuracy experiments
also require the external grounder and cannot inherit single-Qwen
runtime measurements.

\begin{evidencetable}
\centering
\small
\setlength{\tabcolsep}{0pt}
\begin{tabular*}{\linewidth}{@{\extracolsep{\fill}}lccccc@{}}
\toprule
Bench/source/gate & Acc. & Route & $\Delta$ & 95\% CI & Holm \\
\midrule
V$^{\!*}$/Self/Fix & 51.31 & 27.23 & 1.05 & [-1.05, 3.14] & 1.0000 \\
V$^{\!*}$/Self/Tr. & 50.26 & 0.00 & 0.00 & [0.00, 0.00] & 1.0000 \\
V$^{\!*}$/Qwen/Fix & 64.92 & 27.23 & 14.66 & [9.42, 20.42] & 0.00180 \\
V$^{\!*}$/Qwen/Tr. & 68.06 & 36.65 & 17.80 & [12.04, 23.56] & 0.00180 \\
V$^{\!*}$/InternVL/Fix & 53.40 & 27.23 & 3.14 & [-0.52, 6.81] & 1.0000 \\
V$^{\!*}$/InternVL/Tr. & 55.50 & 88.48 & 5.24 & [0.00, 10.47] & 1.0000 \\
HR-4K/Self/Fix & 44.50 & 47.00 & -0.50 & [-2.20, 1.05] & 1.0000 \\
HR-4K/Self/Tr. & 44.50 & 52.00 & -0.50 & [-2.69, 1.60] & 1.0000 \\
HR-4K/Qwen/Fix & 49.00 & 47.00 & 4.00 & [-0.96, 9.05] & 1.0000 \\
HR-4K/Qwen/Tr. & 46.00 & 92.50 & 1.00 & [-5.91, 7.84] & 1.0000 \\
HR-4K/InternVL/Fix & 48.50 & 47.00 & 3.50 & [0.00, 7.35] & 1.0000 \\
HR-4K/InternVL/Tr. & 51.00 & 92.50 & 6.00 & [0.00, 11.76] & 1.0000 \\
\bottomrule
\end{tabular*}
\captionof{table}{LLaVA saved-source routing. Fix denotes threshold 0.5 and Tr. transfers from the other benchmark family. All 36 exploratory tests across the three answerers share one Holm family.}
\label{tab:new-routing-llava}
\end{evidencetable}

\begin{evidencetable}
\centering
\small
\setlength{\tabcolsep}{0pt}
\begin{tabular*}{\linewidth}{@{\extracolsep{\fill}}lccccc@{}}
\toprule
Bench/source/gate & Acc. & Route & $\Delta$ & 95\% CI & Holm \\
\midrule
V$^{\!*}$/Self/Fix & 67.02 & 8.90 & 0.52 & [0.00, 1.57] & 1.0000 \\
V$^{\!*}$/Self/Tr. & 69.11 & 37.70 & 2.62 & [-0.52, 5.76] & 1.0000 \\
V$^{\!*}$/Qwen/Fix & 69.63 & 8.90 & 3.14 & [0.52, 6.28] & 1.0000 \\
V$^{\!*}$/Qwen/Tr. & 74.87 & 28.80 & 8.38 & [3.65, 13.61] & 0.06900 \\
V$^{\!*}$/InternVL/Fix & 65.97 & 8.90 & -0.52 & [-1.57, 0.00] & 1.0000 \\
V$^{\!*}$/InternVL/Tr. & 70.68 & 75.92 & 4.19 & [1.05, 7.85] & 1.0000 \\
HR-4K/Self/Fix & 56.50 & 16.50 & -0.50 & [-2.15, 1.04] & 1.0000 \\
HR-4K/Self/Tr. & 60.50 & 60.50 & 3.50 & [0.00, 7.46] & 1.0000 \\
HR-4K/Qwen/Fix & 59.50 & 16.50 & 2.50 & [-0.48, 5.56] & 1.0000 \\
HR-4K/Qwen/Tr. & 63.00 & 79.50 & 6.00 & [0.99, 11.35] & 1.0000 \\
HR-4K/InternVL/Fix & 59.00 & 16.50 & 2.00 & [-1.01, 5.13] & 1.0000 \\
HR-4K/InternVL/Tr. & 66.00 & 94.50 & 9.00 & [4.41, 13.92] & 0.02080 \\
\bottomrule
\end{tabular*}
\captionof{table}{MiniCPM saved-source routing. Fix denotes threshold 0.5 and Tr. transfers from the other benchmark family. All 36 exploratory tests across the three answerers share one Holm family.}
\label{tab:new-routing-minicpm4}
\end{evidencetable}

\begin{evidencetable}
\centering
\small
\setlength{\tabcolsep}{0pt}
\begin{tabular*}{\linewidth}{@{\extracolsep{\fill}}lccccc@{}}
\toprule
Bench/source/gate & Acc. & Route & $\Delta$ & 95\% CI & Holm \\
\midrule
V$^{\!*}$/Self/Fix & 41.88 & 4.71 & -1.05 & [-3.14, 1.05] & 1.0000 \\
V$^{\!*}$/Self/Tr. & 41.36 & 93.19 & -1.57 & [-7.33, 4.19] & 1.0000 \\
V$^{\!*}$/Qwen/Fix & 44.50 & 4.71 & 1.57 & [0.00, 3.66] & 1.0000 \\
V$^{\!*}$/Qwen/Tr. & 70.68 & 95.29 & 27.75 & [19.90, 35.60] & 0.00180 \\
V$^{\!*}$/InternVL/Fix & 42.93 & 4.71 & 0.00 & [-1.57, 1.57] & 1.0000 \\
V$^{\!*}$/InternVL/Tr. & 53.40 & 95.29 & 10.47 & [5.24, 15.71] & 0.00825 \\
HR-4K/Self/Fix & 39.50 & 19.50 & -2.50 & [-5.53, 0.49] & 1.0000 \\
HR-4K/Self/Tr. & 40.50 & 4.00 & -1.50 & [-3.38, 0.00] & 1.0000 \\
HR-4K/Qwen/Fix & 40.00 & 19.50 & -2.00 & [-5.70, 1.55] & 1.0000 \\
HR-4K/Qwen/Tr. & 43.00 & 94.50 & 1.00 & [-4.33, 6.67] & 1.0000 \\
HR-4K/InternVL/Fix & 42.50 & 19.50 & 0.50 & [-2.99, 4.12] & 1.0000 \\
HR-4K/InternVL/Tr. & 51.00 & 84.50 & 9.00 & [3.59, 14.66] & 0.05735 \\
\bottomrule
\end{tabular*}
\captionof{table}{Phi saved-source routing. Fix denotes threshold 0.5 and Tr. transfers from the other benchmark family. All 36 exploratory tests across the three answerers share one Holm family.}
\label{tab:new-routing-phi}
\end{evidencetable}

\section{Global-View Availability and Reintegration}
\label{app:context}

The original reinspection path includes both original and crop, so it
does not physically remove the global image. We separately manipulate
global availability and image order on the complete Diagram+Table and
V$^{\!*}$ populations. Let O denote original and C localized crop.
The six conditions are direct, O,O, O,C, C,C, C only, and C,O.
They share the answer text, scorer, and frozen answerer. The study has
36,744 semantic records, with 48 matching cache-disabled checks.
Tables~\ref{tab:new-context} and~\ref{tab:new-context-tests} report all
conditions and the four primary contrasts.

\begin{evidencetable}
\centering
\small
\setlength{\tabcolsep}{0pt}
\begin{tabular*}{\linewidth}{@{\extracolsep{\fill}}lcc@{}}
\toprule
View & Dgm.+Tbl. & V$^{\!*}$ \\
\midrule
Direct & 80.11 & 79.06 \\
O,O & 81.14 & 78.01 \\
O,C & 79.50 & 89.53 \\
C,C & 31.55 & 83.77 \\
C only & 30.00 & 82.72 \\
C,O & 79.47 & 90.05 \\
\bottomrule
\end{tabular*}
\captionof{table}{Complete global-view availability and order intervention. O is the original image and C the localized crop. The standard O,C path retains global context. All 5,933 Diagram+Table and 191 V* questions remain.}
\label{tab:new-context}
\end{evidencetable}

\begin{evidencetable}
\centering
\small
\setlength{\tabcolsep}{0pt}
\begin{tabular*}{\linewidth}{@{\extracolsep{\fill}}lcccc@{}}
\toprule
Comparison & $\Delta$ & 95\% CI & $p$ & Holm \\
\midrule
Dgm.+Tbl./retain & 47.95 & [46.49, 49.41] & 0.00005 & 0.00020 \\
Dgm.+Tbl./order & -0.03 & [-0.76, 0.73] & 0.96475 & 1.0000 \\
V$^{\!*}$/retain & 5.76 & [2.09, 9.95] & 0.00739 & 0.02216 \\
V$^{\!*}$/order & 0.52 & [-3.66, 4.71] & 1.0000 & 1.0000 \\
\bottomrule
\end{tabular*}
\captionof{table}{Four primary context tests. Retain is (O,C) minus (C,C). Order is (C,O) minus (O,C). All four comparisons share one Holm family.}
\label{tab:new-context-tests}
\end{evidencetable}

The availability contrast, (O,C) minus (C,C), changes the first view
while holding the crop fixed. Its Diagram+Table effect is 47.95 points
with CI \([46.49,49.41]\) and Holm \(p=0.00020\). The V$^{\!*}$ effect
is 5.76 points with Holm \(p=0.0222\). The order contrast, (C,O) minus
(O,C), preserves the visual-token count and detects no difference on
either benchmark. These order nulls do not establish equivalence.

The physical-removal condition actually removes a global view in 5,722
Diagram+Table and 182 V$^{\!*}$ cases. Invalid or full-image crops are
not counted as removals. Among 5,433 perception and 500 reasoning
Diagram+Table questions, global retention gains are 49.44 and 31.80
points, both with Holm \(p=0.00040\) in the secondary stratum family.
Order changes are \(-0.31\) and \(+3.00\) points, with Holm \(p=1\)
and \(0.4522\). On V$^{\!*}$, retention gains for the 129 half-covered
cases and 62 remaining cases are 3.88 and 9.68 points. Neither stratum
passes its secondary family. The full-population availability experiment
supports the importance of global context without attributing every
O,C failure to physical context loss.

\section{Final-Answer Budgets and Executed Resources}
\label{app:executed-resources}

\subsection{Whole-Image Token Brackets}

The 2MP stress test in Section F is not equal-token. The new experiment
matches the final-answer budget using lower and upper native whole-image
grids around each localized visual-token count. The target sums the
original and crop grids after spatial merging. With patch size 14 and
merge size two, candidate area budgets are \(B\,28^2\) for integer
\(B\) from four through \(\max(256,2T)\), where \(T\) is the target token
count. The default grid is also a candidate. We select the closest attainable
grid on each side, breaking ties in favor of the default and then the smaller
integer budget. Each global condition contains one complete original image.
Only processor area constraints change. Both brackets are retained
on all 191 V$^{\!*}$ and 200 HR-4K questions. There are 1,564 semantic
records and 64 matching cache-disabled checks.
Tables~\ref{tab:new-token} and~\ref{tab:new-token-tests} give complete
accuracy, mean-token, and primary-test results.

\begin{evidencetable}
\centering
\small
\setlength{\tabcolsep}{0pt}
\begin{tabular*}{\linewidth}{@{\extracolsep{\fill}}lcc@{}}
\toprule
Benchmark/view & Acc. & Mean tokens \\
\midrule
V$^{\!*}$/Local. & 89.53 & 4834.89 \\
V$^{\!*}$/Lower & 81.68 & 4804.05 \\
V$^{\!*}$/Upper & 81.68 & 4868.36 \\
HR-4K/Local. & 72.50 & 15930.50 \\
HR-4K/Lower & 69.00 & 15836.33 \\
HR-4K/Upper & 68.00 & 16049.11 \\
\bottomrule
\end{tabular*}
\captionof{table}{Both whole-image final-answer token brackets and their mean native visual-token counts. These are final-answer budgets, not equal whole-pipeline FLOPs.}
\label{tab:new-token}
\end{evidencetable}

\begin{evidencetable}
\centering
\small
\setlength{\tabcolsep}{0pt}
\begin{tabular*}{\linewidth}{@{\extracolsep{\fill}}lcccc@{}}
\toprule
Comparison & $\Delta$ & 95\% CI & $p$ & Holm \\
\midrule
V$^{\!*}$/lower & 7.85 & [2.09, 13.61] & 0.01255 & 0.04920 \\
V$^{\!*}$/upper & 7.85 & [2.09, 13.61] & 0.01230 & 0.04920 \\
HR-4K/lower & 3.50 & [0.00, 7.11] & 0.09229 & 0.09570 \\
HR-4K/upper & 4.50 & [0.53, 8.72] & 0.04785 & 0.09570 \\
\bottomrule
\end{tabular*}
\captionof{table}{All four localized-minus-whole-image bracket tests in one Holm family.}
\label{tab:new-token-tests}
\end{evidencetable}

Exact native token matches occur on 24 V$^{\!*}$ and nine HR questions.
Maximum absolute relative lower/upper budget gaps are 2.33\%/2.65\% on
V$^{\!*}$ and 1.54\%/2.14\% on HR. V$^{\!*}$ localized accuracy exceeds
both brackets by 7.85 points, passing the four-test family. HR point
differences are positive but do not pass that family. This intervention
tests final-answer visual allocation. It does not equalize localization
calls, language generation, whole-pipeline FLOPs, or latency.

\subsection{Complete Executed Pipeline}

Sixteen metadata-spaced cases per benchmark are fixed before timing.
The warm-model, batch-one study executes direct, always-active,
fixed-threshold, all-source-transfer, and detail-source-transfer paths.
Timing includes processors, host-to-device transfer, all invoked
generation, parsing, and cropping. It excludes model loading and file I/O.
Cross-request feature, prefix, and key-value caches are disabled.
Standard within-request autoregressive key-value caching remains enabled.
There are 160 timed paths and 160 separate accounting replays.
Table~\ref{tab:new-resources} gives all ten benchmark/path rows.

\begin{evidencetable}
\centering
\small
\setlength{\tabcolsep}{0pt}
\begin{tabular*}{\linewidth}{@{\extracolsep{\fill}}lccc@{}}
\toprule
Benchmark/path & Mean s & Median s & P95 s \\
\midrule
V$^{\!*}$/Direct & 3.81 & 2.26 & 10.01 \\
V$^{\!*}$/Always & 15.23 & 9.04 & 36.40 \\
V$^{\!*}$/Fixed 0.5 & 4.52 & 2.52 & 13.50 \\
V$^{\!*}$/Transfer/all & 7.01 & 6.13 & 19.22 \\
V$^{\!*}$/Transfer/detail & 5.70 & 3.89 & 17.20 \\
HR-4K/Direct & 7.46 & 6.31 & 19.06 \\
HR-4K/Always & 20.93 & 19.49 & 51.97 \\
HR-4K/Fixed 0.5 & 8.03 & 7.54 & 20.18 \\
HR-4K/Transfer/all & 13.30 & 7.60 & 73.37 \\
HR-4K/Transfer/detail & 12.25 & 8.15 & 35.61 \\
\bottomrule
\end{tabular*}
\captionof{table}{Complete batch-one execution measurements on 16 fixed examples per benchmark. Each route invokes the recorded model calls. FLOPs are nominal model-side shape counts. GPU sharing and small samples limit timing generalization.}
\label{tab:new-resources}
\end{evidencetable}
\begin{evidencetable}
\centering
\small
\setlength{\tabcolsep}{0pt}
\begin{tabular*}{\linewidth}{@{\extracolsep{\fill}}lcccc@{}}
\toprule
Benchmark/path & Routed & Calls & Vis. tokens & TFLOPs \\
\midrule
V$^{\!*}$/Direct & 0/16 & 16 & 4698.00 & 108.28 \\
V$^{\!*}$/Always & 16/16 & 48 & 14390.00 & 332.61 \\
V$^{\!*}$/Fixed 0.5 & 0/16 & 16 & 4698.00 & 108.28 \\
V$^{\!*}$/Transfer/all & 3/16 & 22 & 6495.25 & 149.66 \\
V$^{\!*}$/Transfer/detail & 3/16 & 22 & 6495.25 & 149.66 \\
HR-4K/Direct & 0/16 & 16 & 14198.00 & 434.84 \\
HR-4K/Always & 16/16 & 48 & 44203.50 & 1362.83 \\
HR-4K/Fixed 0.5 & 1/16 & 18 & 16050.00 & 490.60 \\
HR-4K/Transfer/all & 4/16 & 24 & 21829.62 & 670.68 \\
HR-4K/Transfer/detail & 5/16 & 26 & 23953.25 & 737.55 \\
\bottomrule
\end{tabular*}
\captionof{table}{Complete executed work on the fixed cases. Calls include direct, localization, and readout when invoked. Nominal model-side FLOPs omit nonmatrix and CPU operations.}
\label{tab:new-resources-work}
\end{evidencetable}

Nominal FLOPs count linear and three-dimensional convolution shapes,
text key-value attention, and vision-window dense attention at two
FLOPs per multiply-accumulate. They exclude normalization, embedding,
pointwise operations, rotary transforms, softmax, and CPU processing.
These are model-side arithmetic counts, not measured kernel instructions.
GPU exclusivity was not maintained at every snapshot, and the
measurements span two sessions. Accordingly, energy cannot be assigned
to the method alone. Empirical P95 is a nearest-rank statistic from only
16 examples. HR all-source-transfer P95 is worse than always-active
despite lower mean time. The results support reduced executed work and
mean latency on the measured cases, without establishing an optimized
serving or energy frontier.

\subsection{Same-Backbone Search Comparison}

Released ZoomEye search \citep{zoomeye2025} is evaluated on all 191 V$^{\!*}$ cases using
Qwen2.5-VL-7B and the same final answer stage. Localized reinspection
scores 89.53\% and ZoomEye 86.39\%. Their paired difference is 3.14
points, with CI \([-2.09,8.38]\) and \(p=0.307\). The comparison matches
backbone and readout, not total search computation. It establishes a
competitive reference and does not establish statistical superiority.
Published DyFo's 81.15\% uses Qwen2-VL-7B under another budget \citep{dyfo2025}.
ActiView is an evaluation benchmark, not a competing inference method \citep{actiview2025}.

\subsection{Published Reference Points and Localization Interfaces}

Published results provide additional context with different backbones
and search budgets. SEAL/V$^{\!*}$ reports 75.39\% on V$^{\!*}$.
DyFo with Qwen2-VL-7B reports 81.15\%. ZoomEye with Qwen2.5-VL-3B
reports 89.01\%, 70.13\%, and 68.38\% on V$^{\!*}$, HR-4K, and
HR-8K. Its InternVL2.5-8B variant reports 84.82\%, 75.13\%, and
73.63\%. Zoom-Refine with InternVL3-78B reports 81.0\% and 74.1\%
on HR-4K and HR-8K. These are published reference points, not matched
reruns. Our clean localized accuracies are 89.53\%, 72.00\%, and
65.88\%, while the original-protocol values remain in the main paper.
The matched Qwen2.5-VL-7B ZoomEye comparison above addresses a different,
same-backbone question. Neither the published cross-backbone numbers nor
its nonsignificant difference establish superiority over all search systems.

The source intervention exposes coordinate-output acquisition.
MLLMs Know Where to Look studies small-detail perception using
attention and gradient interventions \citep{mllmsknow2025}. FOCUS proposes and ranks regions
using internal key-value representations \citep{focus2025}. These interfaces can reveal
localization information that is not expressed by a generated box.
Our fixed-answerer, content, object-level, and source-by-margin controls
attribute the utility of the tested acquisition procedure. They do not
measure every localization signal inside a model. The contribution is
the signed-utility attribution framework and its controlled evidence.

The published reference points are from the V$^{\!*}$ paper \citep{vstar2024},
DyFo Table 3 \citep{dyfo2025}, ZoomEye Table 2 \citep{zoomeye2025}, and Zoom-Refine Table 3 \citep{zoomrefine2025}. Additional
localization references are \emph{MLLMs Know Where to Look:
Training-free Perception of Small Visual Details with Multimodal LLMs}
(ICLR 2025) and \emph{FOCUS: Internal MLLM Representations for Efficient
Fine-Grained Visual Question Answering} (NeurIPS 2025).

\section{Localization-Prompt Robustness}
\label{app:prompt-robustness}

Two fixed alternative prompts test sensitivity to coordinate instructions
on all 191 V$^{\!*}$ examples for each added answerer. P0 uses the saved
self box with fresh answering, P1 requests normalized coordinates with
rephrased wording, and P2 requests original-image pixels. P1 is
\begin{flushleft}\small\ttfamily
Identify the rectangular image region containing the visual evidence needed
to answer the question below. Include all objects needed for the answer
while keeping the region tight.\\
Question: [question]\\
Return only [x1, y1, x2, y2]. Coordinates must use a 0 to 1000 scale relative
to the full image, with x increasing to the right and y increasing downward.
Do not answer the question or add other text.
\end{flushleft}
P2 is
\begin{flushleft}\small\ttfamily
The original image is [width] pixels wide and [height] pixels high. Locate
the region containing the visual evidence needed to answer this question:
[question]\\
Return only a bounding box [x1, y1, x2, y2] in the original image's pixel
coordinates. Include all objects needed for the answer while keeping the
region tight. Use 0 <= x1 < x2 <= [width] and 0 <= y1 < y2 <= [height].
Do not answer the question or add other text.
\end{flushleft}

P1 accepts \([0,1]\) fractions and otherwise uses thousand-scale units.
P2 also accepts unambiguous fractions but otherwise uses original pixels.
It never guesses normalized units from an output being below 1000.
Both receive the same 5\% expansion and validation. P0's expanded crop
is not expanded a second time. Direct, Qwen-source, repeat, and P0 answers
are freshly reproduced in this environment. Every template and model is
reported in Tables~\ref{tab:new-prompts} and~\ref{tab:new-prompt-tests}.

\begin{evidencetop}
\centering
\small
\setlength{\tabcolsep}{0pt}
\begin{tabular*}{\linewidth}{@{\extracolsep{\fill}}lcccccc@{}}
\toprule
Answerer & Direct & Repeat & P0 & P1 & P2 & Qwen \\
\midrule
LLaVA & 50.26 & 54.45 & 45.55 & 43.46 & 39.79 & 74.35 \\
MiniCPM & 66.49 & 70.16 & 68.06 & 70.68 & 66.49 & 80.63 \\
Phi & 42.93 & 41.36 & 41.36 & 42.93 & 40.84 & 71.20 \\
\bottomrule
\end{tabular*}
\captionof{table}{Complete V* grounding-prompt robustness. P0 replays saved self boxes. P1 requests normalized coordinates with rephrased wording, and P2 requests original-image pixels. All answer conditions are rerun in the same environment.}
\label{tab:new-prompts}
\end{evidencetop}

\begin{evidencetop}
\centering
\small
\setlength{\tabcolsep}{0pt}
\begin{tabular*}{\linewidth}{@{\extracolsep{\fill}}lcccc@{}}
\toprule
Comparison & $\Delta$ & 95\% CI & $p$ & Holm \\
\midrule
LLaVA/P1 & 30.89 & [23.56, 38.22] & 0.00005 & 0.00030 \\
LLaVA/P2 & 34.55 & [26.70, 42.41] & 0.00005 & 0.00030 \\
MiniCPM/P1 & 9.95 & [3.14, 16.75] & 0.00710 & 0.00710 \\
MiniCPM/P2 & 14.14 & [7.85, 20.42] & 0.00015 & 0.00030 \\
Phi/P1 & 28.27 & [20.42, 36.13] & 0.00005 & 0.00030 \\
Phi/P2 & 30.37 & [22.51, 38.23] & 0.00005 & 0.00030 \\
\bottomrule
\end{tabular*}
\captionof{table}{Six Qwen-source-minus-new-self-prompt tests, corrected together. These alternatives test robustness to two fixed prompt changes without exhaustive prompt optimization.}
\label{tab:new-prompt-tests}
\end{evidencetop}

All six Qwen-source-minus-new-self-prompt tests survive their Holm family.
The maximum adjusted \(p\) is 0.0071, and the smallest effect is 9.95
points. This supports robustness to the two tested instructions, without
exhaustive prompt optimization. No new-template-minus-P0 comparison
survives its separate six-test family. Validity is not target coverage.
For example, Phi P1 has 99.48\% valid boxes but 8.90\% all-target
half-coverage. LLaVA P2 improves validity to 72.77\% but reaches only
6.81\% target half-coverage.

The both-valid Qwen-minus-self effects for LLaVA P1/P2 are 31.00/43.18
points, MiniCPM 9.59/8.33, and Phi 29.28/29.25. These are secondary
unadjusted sensitivities. MiniCPM P2 uses 48 examples and its CI
\([-2.08,18.75]\) includes zero. The other subsets do not justify a
claim that every valid-box comparison is significant.

There are 3,438 semantic answer records, 2,855 actual answer calls,
1,146 new grounding calls, and 24 additional cache-disabled checks.
The latter all reproduce the raw outputs. Every answer record agrees
with the frozen scorer. Fixed protocols, complete populations, source
hashes, and statistical replay checks distinguish model generation from
analysis and ensure that repeated conditions are not counted as new
independent images.

\end{document}